\documentclass[11pt,a4paper]{article}

\usepackage[margin=0.90in]{geometry}
\usepackage{amsmath,amssymb,amsthm}
\usepackage{booktabs}
\usepackage{array}
\usepackage{enumitem}
\usepackage{hyperref}
\usepackage[T1]{fontenc}
\usepackage{lmodern}
\usepackage{microtype}
\usepackage{xcolor}
\usepackage{multirow}
\usepackage{graphicx}

\hypersetup{
  colorlinks=true,
  linkcolor=blue!60!black,
  citecolor=green!45!black,
  urlcolor=blue!60!black
}

\newtheorem{theorem}{Theorem}
\newtheorem{lemma}{Lemma}
\newtheorem{proposition}{Proposition}
\newtheorem{corollary}{Corollary}
\theoremstyle{definition}
\newtheorem{definition}{Definition}
\newtheorem{assumption}{Assumption}
\newtheorem{example}{Example}
\theoremstyle{remark}
\newtheorem{remark}{Remark}

\newcommand{\Nz}{\mathbb{N}_0}
\newcommand{\Post}{\mathrm{Post}}
\newcommand{\Min}{\mathrm{Min}}
\newcommand{\Quot}{\mathrm{Quot}}
\newcommand{\supp}{\mathrm{supp}}
\newcommand{\Def}{\mathrm{Def}}
\newcommand{\Uniq}{\mathrm{Uniq}}
\newcommand{\famF}{\mathcal{F}}

\title{\textbf{Exact Information States for Bounded-Budget Multi-Agent Recovery and Fault-Support Attribution}}

\author{Wenyan Peng\\
\small Vinson Technology Pte.\ Ltd., Singapore}

\date{December 2026}

\begin{document}
\maketitle

\begin{abstract}
A coordinator delegates an exclusive resource to $m$ agents; after asynchronous revocation, agent~$i$ may execute up to $K_i \in \Nz$ stale operations. We study worst-case recovery and post-hoc fault-support attribution under budgets $K \in \Nz^m$, where attribution means fault-count support compatibility or unanimity, not causality. Separated logs yield a rectangular envelope (Theorem~1), Level-0 Pareto antichains are exact for recovery (Theorem~2), and coalition-stratified projected antichains $\Quot_{\famF}$ form a strict $(r+1)$-level hierarchy (for nonempty state domains) with one-step universal minimality on nonterminal starting beliefs ($r = |\{i : K_i \ge 1\}|$; Theorem~3). For recovery plus singleton exact support $\{E_{\{i\}}\}$ or unique attribution $\{\Uniq_i\}$, the exact quotients $\Quot^{\mathrm{ex1}}$ and $\Quot^{\mathrm{uniq}}$ (universally minimal on nonterminal starting beliefs; $G \neq \emptyset$) add $m$ bits or $m$ capped integers per state to Level~0 and are classified by $r$ (Theorem~4). A single fixed contract with $\le m+|S|$ actions, two observations, $\{0,1\}^m$-valued costs, and $O(|S|(|S|+m))$ transitions (exact count $|S|(m+d)+d(r+1)$ for $d = |S \setminus (G \cup F)|$) already forces these quotients on nonterminal beliefs ($G \neq \emptyset$; Proposition~1). For unbounded-horizon strategy existence, $\mathrm{Rec}_\infty$ and $\mathrm{RecEx1}_\infty$ (under progress) and $\mathrm{RecUniq}_\infty$ (under aggregate enabling) are \textsc{EXPTIME}-complete for $m=1$ (binary $K_1$) and fixed $m$ (unary $K$), and \textsc{2EXPTIME}-complete for $m=2$ (binary $K$, even with $\{0,1\}^2$-valued costs) and variable $m$ with $K=\mathbf{1}^m$ (Theorem~5, Corollary~1); under progress, $\mathrm{RecUniq}_\infty$ collapses to \textsc{EXPTIME}-complete even for variable $m$ and binary $K$ (Theorem~6). In synthetic decision benchmarks, $\Quot^{\mathrm{uniq}}$ and $\Quot^{\mathrm{ex1}}$ reduce per-state vector-equivalent entries below Level~1 and Full; in pre-registered uniform-sampling runs, Level-0 recall gaps on $E_{\{i\}}$ are 5.2\%--6.9\% (below our 10\% mark) and $\Uniq_i$ episodes are rare (1.3\%--1.7\%).
\end{abstract}

\section{Introduction}
\label{sec:intro}

Multi-agent deployments increasingly delegate parallel authority over shared exclusive resources---such as reservations, inventory allocations, or financial limits---to multiple autonomous agents acting for a single principal. Under asynchronous revocation, cached authority does not vanish instantaneously across replicas or in-flight loops. Recent work on agent authorization revocation shows that execution-count coherence strategies can bound each capability's post-revocation stale operations by a finite cap independent of agent velocity~\cite{parakhin2026bureaucracy}, while noting that adversarial operation scheduling within the remaining budget remains open. (If an agent holds multiple independent unit capabilities, its effective cap $K_i$ is the sum of its delegated capability budgets.)

This setting couples \emph{worst-case coordination} with \emph{post-hoc fault-support attribution}. A single centralized coordinator interacts with a nondeterministic plant over a finite horizon~$h \in \Nz$:
\begin{enumerate}[leftmargin=1.5em]
  \item \textbf{Record correlation:} Separating authorization receipts from counterparty effect logs discards per-request correlation, which we model via the tightest per-$(s,a,t,c)$ rectangular envelope $J^+$ (Theorem~\ref{thm:rect}).
  \item \textbf{Worst-case recovery vs.\ attribution:} Tracking only the lower Pareto antichain $M_\emptyset(B_s)$ of spent fault vectors per state (Level~0) is exact for finite-horizon recovery $W_h$, definite fault occurrence $\Def_i$, and zero-fault possibility $Z$ (Theorem~\ref{thm:l0}). However, Pareto compression discards dominated nonzero vectors and destroys possible-fault, exact-support, and unique-attribution queries. Conversely, storing the full belief set scales as $|S|\prod_{j=1}^m (K_j+1)$, while the natural heuristic of storing $(\Min_\preceq(B_s), \max(B_s))$ fails after one budget-truncating step (Example~\ref{ex:max-refute}).
  \item \textbf{Exact minimal information states:} What is the \emph{exact minimal universal summary} (coarsest Myhill--Nerode quotient valid across all progress-satisfying contracts on~$S$) required to simultaneously decide $W_h$ and each standard attribution query language?
\end{enumerate}

\paragraph{Scope and terminology.}
Throughout this paper, \textquotedblleft attribution\textquotedblright{} and \textquotedblleft blame\textquotedblright{} refer strictly to \emph{set-theoretic compatibility or unanimity of cumulative fault-count supports} across surviving belief states---for example, whether every compatible execution has $\supp(u)=\{i\}$. These predicates do not establish counterfactual causation~\cite{chockler2004responsibility} or normative/moral responsibility (e.g., a stale probe followed by an unrelated counterparty failure can leave only agent~$1$ in $\supp(u)$ even if removing that probe changes nothing). Moreover, our model considers a single centralized coordinator against a nondeterministic plant rather than decentralized multi-coordinator strategy synthesis, and all experiments are synthetic verification and discrete-event simulations with no real LLM agents.

\paragraph{Contributions.}
\begin{enumerate}[leftmargin=1.5em]
  \item \textbf{Coalition-Stratified Projected Antichain Hierarchy (Theorem~\ref{thm:main}, Section~\ref{sec:main}):} For any downward-closed coalition family $\famF \subseteq 2^{[m]}$, we define $\Quot_{\famF}(B) = \{(s, \{M_I(B_s)\}_{I \in \famF}) : s \in \pi_S(B)\}$, where $M_I(B_s)$ is the lower Pareto frontier of vectors with $u_i \ge 1$ on $I$, projected off~$I$. We prove exact commutation via a zero/positive-cost partition $I = I_0 \cup I_1$, exact preservation of $W_h, \Def_i, Z, Q_I, E_I$, one-step universal Myhill--Nerode minimality on nonterminal starting beliefs over progress-satisfying contracts $\mathcal{K}_{\mathrm{prog}}$ (and $\max(1,\max_j K_j)$ steps for binary costs with distinct actions), and a strict $(r+1)$-level hierarchy where $r = |\{i : K_i \ge 1\}|$.
  \item \textbf{Exact Scalar Quotients for Singleton Exact Support and Unique Attribution (Theorem~\ref{thm:scalar}, Section~\ref{sec:scalar}):} We construct and prove the exact, commuting quotients that are one-step universally minimal on nonterminal starting beliefs (when $G \neq \emptyset$): $\Quot^{\mathrm{ex1}}$ (Level~0 plus $m$ bits per state) for $W_h + \{E_{\{i\}}\}$, and $\Quot^{\mathrm{uniq}}$ (Level~0 plus $m$ capped integers per state) for $W_h + \{\Uniq_i\}$. We classify their lattice position by $r = |\{i : K_i \ge 1\}|$. Level~1 is strictly finer than necessary (on nonterminal starting beliefs) for $W_h + \{\Uniq_i\}$ whenever $r \ge 1$, but for $W_h + \{E_{\{i\}}\}$ only when $r \ge 2$: for $r = 1$, $\Quot^{\mathrm{ex1}}$ equals Level~1 (hence Level~1 is necessary on nonterminal starting beliefs). For $r = 2$, $\Quot^{\mathrm{uniq}}$ strictly refines $\Quot^{\mathrm{ex1}}$; for $r \ge 3$ the two are incomparable.
  \item \textbf{Fixed-Contract Realization and Complexity Classification (Proposition~\ref{prop:fixed}, Lemma~\ref{lem:progress-obs}, Theorem~\ref{thm:complexity}, Corollary~\ref{cor:unit-m2}, Theorem~\ref{thm:recuniq-prog}, Section~\ref{sec:complexity}):} We prove that a single fixed contract with $|A| \le m + |S|$ actions, $|O| = 2$ observations, transition costs in $\{0,1\}^m \cap \mathcal{U}_K$, and explicit transition relation size $|S|(m+d) + d(r+1) = O(|S|(|S|+m))$ (where $d = |S \setminus (G \cup F)|$ and $r = |\{j : K_j \ge 1\}|$; tight $\Theta(|S|(|S|+m))$ when $d = \Theta(|S|)$) already realizes the exact Myhill--Nerode congruence of $\Quot_{\famF}$, $\Quot^{\mathrm{ex1}}$, and $\Quot^{\mathrm{uniq}}$ on nonterminal beliefs. We then classify the complexity of deciding unbounded-horizon recovery ($\mathrm{Rec}_\infty$), recovery with singleton exact support ($\mathrm{RecEx1}_\infty$), and recovery with unique attribution ($\mathrm{RecUniq}_\infty$): when $\mathrm{Rec}_\infty$ and $\mathrm{RecEx1}_\infty$ are evaluated under Assumption~\ref{assump:progress} and $\mathrm{RecUniq}_\infty$ is evaluated under aggregate enabling, all three problems are \textsc{EXPTIME}-complete for $m=1$ (binary $K_1$) and fixed $m$ (unary $K$), and \textsc{2EXPTIME}-complete for $m=2$ (binary $K$, even with $\{0,1\}^2$-valued costs) and variable $m$ with unit caps $K = \mathbf{1}^m$. By contrast, when Assumption~\ref{assump:progress} is imposed on $\mathrm{RecUniq}_\infty$ itself, $\mathrm{RecUniq}_\infty$ collapses to \textsc{EXPTIME}-complete even with variable $m$ and binary-encoded caps, explained by a support-preservation obstruction (Lemma~\ref{lem:progress-obs}).
  \item \textbf{Storage Bounds, Finite Verification, and Decision-Level Evaluation (Sections~\ref{sec:alg}--\ref{sec:exp}):} We prove strict per-state vector-count savings for $\Quot^{\mathrm{ex1}}$ and $\Quot^{\mathrm{uniq}}$ over Full for all $m \ge 2, \bar{K} \ge 1$, prove non-attainability of the Level-1 sum-of-widths bound at $(3,2)$ (exact maximum $15$ vs.\ $16$), support our constructions with finite deterministic checks on small caps, fixed-contract partitions, and tiny alternating Turing machine instances, and add a synthetic decision-level benchmark (Experiment~3) exercising $\Uniq_i$-driven surgical revocation and $E_{\{i\}}$-driven single-agent audit dispatch under identical observations.
\end{enumerate}

\section{Related Work and Novelty Boundary}
\label{sec:related}

Our work sits at the intersection of Pareto-point algebra, discrete-event system (DES) diagnosis, and imperfect-information quantitative games. Several established results are closely related and delimit our novelty claim:

\begin{itemize}[leftmargin=1.5em]
  \item \textbf{Pareto-point algebra:} Geilen et al.~\cite{geilen2005pareto} (Propositions~7--9) establish an algebraic calculus of Pareto-minimal sets under union, safe (downward-closed) filtering, and coordinate abstraction. Coordinatewise budget feasibility $u + c \preceq K$ fits directly into their safe-filtering framework, which accounts for much of our Level-0 algebra. However, requiring positivity on a coalition ($u_i \ge 1$ for $i \in I$) is \emph{not} downward-closed. Our contribution in Theorem~\ref{thm:main} is handling this obstruction via coalition-indexed projected frontiers $M_I(B_s)$ and their exact $I = I_0 \cup I_1$ transition commutation.
  \item \textbf{Fault multiplicities and minimalist diagnosis:} Sampath et al.~\cite{sampath1995diagnosability} formalize DES diagnosability. Grastien, Haslum, and Thi\'ebaux~\cite{grastien2023diagnosis} generalize first-principles diagnosis to pointwise-ordered fault multiplicities and positive-support abstraction, while Lamperti and Zanella~\cite{lamperti2024minimalist} study minimalist (subset-minimal) DES diagnosis and explicitly analyze how keeping only minimal diagnoses preserves certain faults while losing alternative explanations. Our setting adds \emph{future coordinatewise budget truncation} ($u + c \preceq K$) after a partial history: dominated vectors cannot be discarded globally because future positive-cost transitions can eliminate them selectively.
  \item \textbf{Imperfect-information games, partial-observation planning, and active diagnosis:} Reif~\cite{reif1984complexity} and Chatterjee, Doyen, Henzinger, and Raskin~\cite{chatterjee2007omega} (\S5, Theorem~5.2) prove \textsc{EXPTIME}-hardness of sure reachability in imperfect-information games via hidden tape-cell monitoring, and formalize the sure-winning knowledge construction and antichain algorithms; our zero-cost / marked-initial-belief \textsc{EXPTIME} lower bounds and fixed-unary upper bounds follow directly from these results. Rintanen~\cite{rintanen2004complexity} (Theorems~14--15) establishes \textsc{2EXPTIME} membership and hardness for partially observable planning (already for acyclic plans) by simulating alternating exponential-space Turing machines with propositional state variables and a watched cell, while Alur, La Torre, and Madhusudan~\cite{alur2003playing} (\S\S3.3--3.4) use address-order checking, local 3-cell configuration windows, and successor-cell challenges enforced by temporal specifications in \textsc{2EXPTIME} game reductions. Our Theorem~\ref{thm:complexity} adapts these alternating-machine checking patterns to explicit-state contracts where equality of exponentially many addresses is enforced solely by two monotone budget coordinates (or variable-dimensional unit caps). Degorre et al.~\cite{degorre2010energy} solve imperfect-information energy games by propagating a minimum scalar energy per state. Here, fault vectors are multi-dimensional and incomparable, and exceeding an adversarial cap prunes a path rather than causing a direct loss. Haar et al.~\cite{haar2017optimal} and Haddad, Lefaucheux, and Schwoon~\cite{haddad2026active} study active diagnosis, quantitative costs/rewards, and optimal diagnoser sizes for synthesizing a controller on a \emph{fixed} plant; by contrast, Theorems~\ref{thm:main}--\ref{thm:scalar} characterize the coarsest Myhill--Nerode information state valid \emph{universally} over all progress-satisfying test contracts on nonterminal beliefs.
  \item \textbf{Accountability and revocation:} Distributed accountability systems such as PeerReview~\cite{haeberlen2007peerreview} rely on signed logs for tamper-evident fault detection, and Parakhin~\cite{parakhin2026bureaucracy} bounds post-revocation operations per capability via execution-count coherence. Structural-model responsibility~\cite{chockler2004responsibility} defines graded counterfactual causality, which is strictly stronger than the fault-count compatibility predicates studied here.
\end{itemize}

In summary, while antichain compression, sure-reachability \textsc{EXPTIME}-hardness, alternating exponential-space game reductions, and possible-vs.-certain fault distinctions are well established, we are not aware of prior work combining (i)~coalition-indexed positive-coordinate projected frontiers with exact $I_0$-partition commutation under future budget truncation, (ii)~the exact scalar quotients $\Quot^{\mathrm{ex1}}$ and $\Quot^{\mathrm{uniq}}$ and their $r$-dependent lattice between Level~0 and Level~1, (iii)~the fixed-contract realization on nonterminal beliefs, and (iv)~the two-budget / unit-cap \textsc{2EXPTIME}-hardness and progress-induced \textsc{EXPTIME} collapse for unique attribution under these semantics.

\section{Formal Model}
\label{sec:model}

Let $\Nz = \{0, 1, 2, \dots\}$ and $[m] = \{1, \dots, m\}$ for $m \ge 1$. A \emph{bounded-budget delegation contract} is a tuple $\mathcal{C} = (S, G, F, A, O, K, J)$ where:
\begin{itemize}[leftmargin=1.5em]
  \item $S$ is a finite set of hidden states with disjoint terminal sets $G, F \subseteq S$ (clean goal and conflict/failure states).
  \item $A \neq \emptyset$ is a finite set of coordinator actions and $O$ is a finite set of public observations (with $|O| \ge 2$ in Section~\ref{sec:main}). In Section~\ref{sec:supporting}, $O = O_r \times O_e$ decomposes into an authorization receipt~$r$ and a counterparty effect reading~$e$.
  \item $K = (K_1, \dots, K_m) \in \Nz^m$ is the vector of per-agent cumulative stale-action (fault) budgets. Let $\mathcal{U}_K = \prod_{j=1}^m \{0,\dots,K_j\}$ with componentwise order $u \preceq v \iff \forall j \in [m],\; u_j \le v_j$.
  \item $J : S \times A \to 2^{S \times O \times \Nz^m}$ is a finite transition relation of allowed triples $(t, o, c)$ (successor state, observation, non-negative fault-cost increment). For $s \in G \cup F$, transitions remain in $s$ with cost $\mathbf{0}$ (accounting freezes upon entering $G \cup F$).
\end{itemize}

\begin{assumption}[Progress / Zero-Cost Baseline]
\label{assump:progress}
For every $(s, a) \in S \times A$, there exists at least one zero-cost transition $(t, o, \mathbf{0}) \in J(s, a)$.
\end{assumption}

Assumption~\ref{assump:progress} ensures that every hidden pair $(s, u) \in S \times \mathcal{U}_K$ has at least one feasible successor under every action~$a$, including at $u = K$. Note that it does not guarantee progress toward $G$ (a zero-cost self-loop outside $G$ can prevent recovery forever), nor does it force a specific observation; rather, it rules out \emph{mixed deadlock}. Without Assumption~\ref{assump:progress}, if $B = \{(x,\mathbf{0}), (y,\mathbf{0})\}$ with $K=\mathbf{0}$, where $x$'s only edge to $g \in G$ costs $1$ and $y$ has a zero-cost edge to $g$, then the aggregate nonemptiness check $\bigcup_o \Post_{a,o}(B) \neq \emptyset$ passes and declares $W_1(B)=\mathrm{True}$ even though $x$ is deadlocked. Under Assumption~\ref{assump:progress}, every pair $(s,u) \in B$ remains enabled.

\paragraph{Belief states and exact updates.}
A \emph{belief state} is a subset $B \subseteq S \times \mathcal{U}_K$. Write $B_s = \{u \in \mathcal{U}_K : (s,u) \in B\}$ and $\pi_S(B) = \{s \in S : B_s \neq \emptyset\}$. Upon action $a \in A$ and observation $o \in O$, the exact belief update is
\begin{equation}
\label{eq:post}
  \Post_{a,o}(B) = \bigl\{(t, u + c) : (s, u) \in B,\; (t, o, c) \in J(s, a),\; u + c \preceq K\bigr\}.
\end{equation}
Notice that $J(s,a)$ does not depend on the spent vector $u$; feasibility depends on $u$ only through $u + c \preceq K$. For a finite action--observation word $\sigma = (a_1,o_1)\cdots(a_\ell,o_\ell)$, write $\Post_\sigma(B)$ for the iterated update.

\paragraph{Worst-case finite-horizon recovery.}
The coordinator wins within horizon $h \in \Nz$, written $W_h(B)$, iff:
\begin{itemize}[leftmargin=1.5em]
  \item $W_0(B) \iff \pi_S(B) \subseteq G$;
  \item for $h \ge 1$, $W_h(B)$ holds iff $\pi_S(B) \subseteq G$, or both $\pi_S(B) \cap F = \emptyset$ and $\exists a \in A$ such that $\bigcup_{o \in O} \Post_{a,o}(B) \neq \emptyset$ and $\forall o \in O,\; \Post_{a,o}(B) \neq \emptyset \implies W_{h-1}(\Post_{a,o}(B))$.
\end{itemize}
By convention on the empty belief $B = \emptyset$ (an observation trace ruled out by the model), $\pi_S(\emptyset) = \emptyset \subseteq G$, so $W_h(\emptyset) = \mathrm{True}$ and $\Def_i(\emptyset) = \mathrm{True}$ vacuously, whereas $Z(\emptyset) = Q_I(\emptyset) = E_I(\emptyset) = \Uniq_i(\emptyset) = \mathrm{False}$. An impossible trace is never evidence against an agent.

\paragraph{Fault-support attribution queries.}
For $u \in \mathcal{U}_K$, let $\supp(u) = \{i \in [m] : u_i \ge 1\}$. We study five predicates:
\begin{enumerate}[leftmargin=1.5em]
  \item \emph{Definite fault occurrence of agent~$i$:} $\Def_i(B) \equiv \forall (s,u) \in B,\; u_i \ge 1$.
  \item \emph{Zero-fault possibility:} $Z(B) \equiv \exists (s, \mathbf{0}) \in B$.
  \item \emph{Coalitional possible-fault ($I \subseteq [m]$):} $Q_I(B) \equiv \exists (s, u) \in B,\; \forall i \in I,\; u_i \ge 1$. Note $Q_\emptyset(B) \equiv (B \neq \emptyset)$ (feasibility), and $Q_{\{i\}}(B)$ is marginal possible-fault of agent~$i$.
  \item \emph{Exact-support query ($I \subseteq [m]$; non-monotone under cost increments, though monotone under belief inclusion $B \subseteq B'$):} $E_I(B) \equiv \exists (s, u) \in B,\; \supp(u) = I$.
  \item \emph{Unique single-agent fault attribution:} $\Uniq_i(B) \equiv (B \neq \emptyset) \land \forall (s, u) \in B,\; \supp(u) = \{i\}$.
\end{enumerate}

\section{Supporting Foundations: Rectangular Envelopes and Level-0 Compression}
\label{sec:supporting}

\subsection{Joint versus Separated Records}
Suppose $O = O_r \times O_e$. When authorization receipts and counterparty effects are recorded without per-request alignment, we model the minimal loss of correlation by replacing each $(s,a,t,c)$ slice $J(s,a)|_{t,c} = \{(r,e) : (t,(r,e),c) \in J(s,a)\}$ with its Cartesian product:
\[
  J^+(s,a) = \bigcup_{(t,c)} \{t\} \times \bigl(\pi_r(J(s,a)|_{t,c}) \times \pi_e(J(s,a)|_{t,c})\bigr) \times \{c\}.
\]
Thus $J^+$ is the least rectangular extension conditional on $(s,a,t,c)$: it preserves successor states and costs, and represents a lower bound on information loss (a real logger that mixes fields across distinct $(t,c)$ slices can lose even more).

\begin{theorem}[Joint Record Separation]
\label{thm:rect}
Under Assumption~\ref{assump:progress}, let $W_h^J$ and $W_h^{J^+}$ denote horizon-$h$ winning under $J$ and $J^+$:
\begin{enumerate}[label=(\alph*),leftmargin=1.8em]
  \item For all $B$ and $h \ge 0$, $W_h^{J^+}(B) \implies W_h^J(B)$.
  \item There exists a progress-satisfying contract with $m=2$ and $K=(0,0)$ where $W_2^J(B)$ holds while $W_h^{J^+}(B)$ fails for all $h \ge 0$.
  \item If $J(s,a)|_{t,c}$ is rectangular for every $(s,a,t,c)$, then $J^+ = J$ and $W_h^{J^+} = W_h^J$.
\end{enumerate}
\end{theorem}

\begin{proof}
(a) Since $J(s,a) \subseteq J^+(s,a)$ for all $(s,a)$, $\Post_{a,o}^J(B) \subseteq \Post_{a,o}^{J^+}(B)$ for every $B, a, o$. Under Assumption~\ref{assump:progress}, both $J$ and $J^+$ keep every $(s,u)$ enabled on every nonempty belief, preventing mixed deadlock from reversing inclusion; by induction on $h$ with the stronger hypothesis $(B \subseteq D \land W_h^{J^+}(D)) \implies W_h^J(B)$, any winning strategy under $J^+$ wins under $J$. (Without Assumption~\ref{assump:progress}, mixed deadlock can reverse (a) by letting $J^+$ merge a deadlocked state $x$ with a winning state $y$.)
(b) Take $S = \{x, y, g, f\}$, $G=\{g\}$, $F=\{f\}$, $O=\{0,1\}^2$, $A=\{\mathrm{probe}, b_x, b_y\}$, and $c=\mathbf{0}$ everywhere (with zero-cost self-loops on $g,f$). Under $\mathrm{probe}$, $x$ stays in $x$ emitting $(0,0)$ or $(1,1)$, while $y$ stays in $y$ emitting $(0,1)$ or $(1,0)$. Action $b_x$ maps $x \to g$ and $y \to f$ emitting $(0,0)$; $b_y$ does the reverse. From $B_0 = \{(x,\mathbf{0}), (y,\mathbf{0})\}$, under $J$ one probe isolates $x$ or $y$ and wins in $h=2$ steps. Under $J^+$, both $x$ and $y$ emit all of $\{0,1\}^2$ on $\mathrm{probe}$, leaving $B_0$ invariant, while $b_x$ and $b_y$ both admit $f$; hence $W_h^{J^+}(B_0) = \mathrm{False}$ for all $h \ge 0$.
(c) Immediate from $J^+ = J$.
\end{proof}

\subsection{Level-0 Pareto Antichain Compression and Heuristic Failures}
For $U \subseteq \mathcal{U}_K$, let $\Min_\preceq(U) = \{u \in U : \neg \exists v \in U,\; v \prec u\}$ and $\mathrm{Comp}_0(B) = \{(s, u) : s \in \pi_S(B),\; u \in \Min_\preceq(B_s)\}$.

\begin{theorem}[Exactness of Level-0 Recovery Compression]
\label{thm:l0}
Under Assumption~\ref{assump:progress}:
\begin{enumerate}[label=(\alph*),leftmargin=1.8em]
  \item $\mathrm{Comp}_0(\Post_{a,o}(B)) = \mathrm{Comp}_0(\Post_{a,o}(\mathrm{Comp}_0(B)))$ for all $B, a, o$.
  \item $W_h(B) \iff W_h(\mathrm{Comp}_0(B))$ for all $B$ and $h \ge 0$.
  \item For $m \ge 2$, pure subset reduction (e.g., keeping one representative per state) cannot miss a true win but can produce \emph{false wins} (unsound); conversely, pooling budgets into a scalar sum $\sum_i K_i$ cannot create a false win but can \emph{miss true wins} (incomplete).
\end{enumerate}
\end{theorem}

\begin{proof}
Parts (a)--(b) are the $\famF = \{\emptyset\}$ case of Theorem~\ref{thm:main}(1)--(2). For (c), take $m=2, K=(1,1)$ (padded with zeros for $m>2$) where action $a_i$ reaches $G$ with cost $\mathbf{0}$ and $F$ with cost $e_i$. On $B = \{(s,(1,0)), (s,(0,1))\}$, $W_1(B) = \mathrm{False}$, whereas keeping only $(1,0)$ drops $(0,1)$ and falsely declares $a_1$ winning. Conversely, on $B' = \{(s,(1,0))\}$, $a_1$ wins in $h=1$ step, whereas scalar pooling (mapping each spent vector $u$ and edge cost $c$ to its coordinate sums $\sum_i u_i$ and $\sum_i c_i$, giving $K_{\mathrm{tot}}=2$ and spent~$1$) leaves residual budget~$1$, admitting the conflict transition and missing the win. Under Assumption~\ref{assump:progress}, subset reduction shrinks posteriors (monotonicity prevents missed wins) while pooling enlarges feasible transitions (preventing false wins).
\end{proof}

\begin{example}[Refutation of the Per-Agent-Max Heuristic]
\label{ex:max-refute}
Let $m=2, K=(1,1)$, and consider
\[
  B_1 = \{(s,(0,0)), (s,(1,0)), (s,(0,1))\}, \qquad
  B_2 = \{(s,(0,0)), (s,(1,1))\}.
\]
Both have identical Level-0 frontier $\Min_\preceq = \{(0,0)\}$ and identical coordinatewise maximum $(1,1)$. Give action~$a$ a zero-cost self-loop $(s, o_0, \mathbf{0})$ (satisfying Assumption~\ref{assump:progress}) and a test edge $(t, o_1, (0,1))$. On $o_1$:
\[
  \Post_{a,o_1}(B_1) = \{(t,(0,1)), (t,(1,1))\}, \qquad
  \Post_{a,o_1}(B_2) = \{(t,(0,1))\}.
\]
After one step, $Q_{\{1\}}(\Post_{a,o_1}(B_1)) = \mathrm{True}$ whereas $Q_{\{1\}}(\Post_{a,o_1}(B_2)) = \mathrm{False}$ (and $\Uniq_2$ flips from $\mathrm{False}$ to $\mathrm{True}$). Any update using only $(\Min_\preceq(B_s), \max(B_s))$ fails.
\end{example}

\section{Coalition-Stratified Projected Antichain Hierarchy}
\label{sec:main}

Let $\famF \subseteq 2^{[m]}$ be any \emph{downward-closed} family of coalitions ($\emptyset \in \famF$, and $J \subseteq I \in \famF \implies J \in \famF$). For $I \subseteq [m]$ and $u \in \mathcal{U}_K$, let $u_{-I} = (u_j)_{j \notin I} \in \prod_{j \notin I} \{0,\dots,K_j\}$ (with $u_{-[m]} = \varepsilon$, the empty tuple), ordered componentwise by $\preceq_{-I}$.

\begin{definition}[Coalition-Stratified Projected Antichain Quotient]
\label{def:quot}
For $s \in S$ and $I \in \famF$, define the $I$-eligible set $B_{s,I} = \{u \in B_s : \forall i \in I,\; u_i \ge 1\}$ and its projected lower antichain
\begin{equation}
\label{eq:MI}
  M_I(B_s) = \Min_{\preceq_{-I}}\bigl(\{u_{-I} : u \in B_{s,I}\}\bigr) \subseteq \prod_{j \notin I} \{0,\dots,K_j\}.
\end{equation}
Set $\Quot_{\famF}(B) = \{(s, \{M_I(B_s)\}_{I \in \famF}) : s \in \pi_S(B)\}$. For $0 \le k \le m$, call $\famF_k = \{I \subseteq [m] : |I| \le k\}$ the \emph{Level-$k$ quotient}.
\end{definition}

In Example~\ref{ex:max-refute}, $M_{\{1\}}(B_{1,s}) = \{(0)\} \neq \{(1)\} = M_{\{1\}}(B_{2,s})$, so Level~1 separates $B_1$ and $B_2$.

\begin{theorem}[Exactness, Universal Minimality, and Strict Hierarchy]
\label{thm:main}
Fix $S, G, F, K \in \Nz^m$, and let $\famF \subseteq 2^{[m]}$ be downward-closed. Let $\mathcal{K}_{\mathrm{prog}}$ be the class of finite progress-satisfying contracts on $(S, G, F, K)$ with $A \neq \emptyset$, $|O| \ge 2$, and transition costs $c \in \mathcal{U}_K$.
\begin{enumerate}[label=(\arabic*),leftmargin=1.8em]
  \item \textbf{Exact Commutation.} There exists an explicit direct operator $\Post^{\famF}_{a,o}$ acting solely on $\Quot_{\famF}(B)$ such that for all $B, a, o$ (even without Assumption~\ref{assump:progress}), $\Quot_{\famF}(\Post_{a,o}(B)) = \Post^{\famF}_{a,o}(\Quot_{\famF}(B))$. (While commutation holds unconditionally, the recovery semantics of $W_h$ and its equivalence to sure-winning play assume Assumption~\ref{assump:progress}.)
  \item \textbf{Query Preservation.} $\Quot_{\famF}(B)$ determines $W_h(B)$ (for all $h \ge 0$), $\Def_i(B)$ ($i \in [m]$), and $Z(B)$ (already at Level~0), as well as $Q_I(B)$ and $E_I(B)$ for every $I \in \famF$, after any finite action--observation word $\sigma$.
  \item \textbf{One-Step Universal Minimality (Myhill--Nerode Lower Bound).} For any two beliefs $B_1, B_2$ supported on nonterminal states $S \setminus (G \cup F)$, $B_1$ and $B_2$ agree on all future queries $\{Q_I\}_{I \in \famF}$ (including feasibility $Q_\emptyset$) across all contracts in $\mathcal{K}_{\mathrm{prog}}$ and all words $\sigma$ \emph{if and only if} $\Quot_{\famF}(B_1) = \Quot_{\famF}(B_2)$. Moreover:
  \begin{itemize}[leftmargin=1.2em]
    \item whenever $\Quot_{\famF}(B_1) \neq \Quot_{\famF}(B_2)$, separation occurs in \emph{one step} using a single action;
    \item if $G \neq \emptyset$ and $B_1, B_2$ are supported on $S \setminus (G \cup F)$, any Level-0 difference ($M_\emptyset$) is also separated in one step by $W_1$ alone;
    \item if $Q_\emptyset$ is omitted from $\{Q_{\{i\}}\}_{i \in [m]}$ at Level~1 ($\famF_1$), $\{Q_{\{i\}}\}$ alone still achieves one-step separation whenever $K \neq \mathbf{0}$ (and with $W_1$ whenever $G \neq \emptyset$);
    \item if transition costs are restricted to $\{0,1\}^m$ and distinct actions $a_1,\dots,a_d$ are permitted, separation occurs within $d \le \max(1, \max_j K_j)$ steps. (With a fixed single-action, two-observation alphabet, a single nonterminal state $S = \{s\}$ with $G = F = \emptyset$, and feasibility-only queries $\famF = \{\emptyset\}$, $d=2$ does not suffice in general: e.g., $K=(2,1)$, $B_1=\{(s,(0,0))\}$, $B_2=\{(s,(1,0)),(s,(0,1))\}$.)
  \end{itemize}
  \item \textbf{Strict Hierarchy.} Let $P = \{i \in [m] : K_i \ge 1\}$ and $r = |P|$. Over all beliefs whenever $S \neq \emptyset$ (and over nonterminal beliefs whenever $S \setminus (G \cup F) \neq \emptyset$), for every $0 \le k < r$, $\Quot_{\famF_k}$ is strictly coarser than $\Quot_{\famF_{k+1}}$, while all levels $k \ge r$ coincide. Thus there are exactly $r + 1$ distinct levels (equaling $m+1$ iff all $K_i \ge 1$).
\end{enumerate}
\end{theorem}

\begin{proof}
\textbf{Part (1).} Given $Q = \Quot_{\famF}(B)$, for each $t \in S$ and $I \in \famF$, form the candidate set $C_{t,I}$ by iterating over every $(s, \{M_J\}_{J \in \famF}) \in Q$ and every $(t, o, c) \in J(s,a)$: partition $I = I_0 \cup I_1$ where $I_0 = \{i \in I : c_i = 0\} \in \famF$ (by downward closure) and $I_1 = \{i \in I : c_i \ge 1\}$. For each $p \in M_{I_0}(B_s)$, test $p_j + c_j \le K_j$ for all $j \notin I_0$ (\emph{before} projecting off $I_1$), and if feasible insert $(p_j + c_j)_{j \notin I}$ into $C_{t,I}$. Set $\Post^{\famF}_{a,o}(Q) = \{(t, \{\Min_{\preceq_{-I}}(C_{t,I})\}_{I \in \famF}) : C_{t,\emptyset} \neq \emptyset\}$.
Let $B' = \Post_{a,o}(B)$.
\emph{Soundness:} Every $p \in M_{I_0}(B_s)$ has a witness $w \in B_{s,I_0}$ with $w_{-I_0} = p$. Since $c_i = 0$ on $I_0$, $(w+c)_i = w_i \in [1, K_i]$ for $i \in I_0$; for $j \notin I_0$, $(w+c)_j = p_j + c_j \le K_j$, and for $i \in I_1$, $(w+c)_i \ge c_i \ge 1$. Hence $w + c \in B'_{t,I}$ and $(w+c)_{-I} = (p_j + c_j)_{j \notin I}$, so $C_{t,I} \subseteq \{v_{-I} : v \in B'_{t,I}\}$.
\emph{Coverage:} For any $v = u + c \in B'_{t,I}$, $u \in B_s$ satisfies $u_i \ge 1$ on $I_0$ (as $c_i = 0$), so $u \in B_{s,I_0}$. Finiteness yields $p \in M_{I_0}(B_s)$ with $p \preceq_{-I_0} u_{-I_0}$. Because $J(s,a)$ is independent of $u$, $p_j + c_j \le u_j + c_j \le K_j$ for all $j \notin I_0$, so $(p_j + c_j)_{j \notin I} \in C_{t,I}$ and dominates $v_{-I}$ from below. Thus $\Min_{\preceq_{-I}}(C_{t,I}) = M_I(B'_t)$, and $t \in \pi_S(B') \iff C_{t,\emptyset} \neq \emptyset$.

\medskip
\noindent\textbf{Part (2).} $W_h(B)$ follows by induction on $h$ from Part~(1) with $\famF_0 = \{\emptyset\}$. $\Def_i(B) \iff \forall s \in \pi_S(B), \forall w \in M_\emptyset(B_s),\; w_i \ge 1$ (since every $u \in B_s$ dominates some $w \in M_\emptyset(B_s)$). $Z(B) \iff \exists s,\; \mathbf{0} \in M_\emptyset(B_s)$. $Q_I(B) \iff \exists s,\; M_I(B_s) \neq \emptyset$. Finally, $u \in B_s$ has $\supp(u)=I$ iff $u \in B_{s,I}$ and $u_{-I} = \mathbf{0}_{-I}$; since $\mathbf{0}_{-I}$ is the unique bottom of $\Nz^{m-|I|}$, $E_I(B) \iff \exists s,\; \mathbf{0}_{-I} \in M_I(B_s)$ (for $I=[m]$, $M_{[m]}(B_s) = \{\varepsilon\}$ vs.\ $\emptyset$). Empty-belief conventions hold trivially.

\medskip
\noindent\textbf{Part (3).} ($\Leftarrow$) follows from Parts~(1)--(2). ($\Rightarrow$) Suppose $\Quot_{\famF}(B_1) \neq \Quot_{\famF}(B_2)$ (treating absent states as having empty frontiers). Pick $o_0 \neq o^* \in O$. Swapping $B_1, B_2$ if needed, there exist $s^* \in S$, $I^* \in \famF$, and $p \in M_{I^*}(B_{1,s^*})$ such that no $q \in M_{I^*}(B_{2,s^*})$ satisfies $q \preceq_{-I^*} p$. Define $c \in \mathcal{U}_K$ by $c_i = 0$ ($i \in I^*$) and $c_j = K_j - p_j$ ($j \notin I^*$). Construct a single-action contract in $\mathcal{K}_{\mathrm{prog}}$ giving every state $s$ the zero-cost loop $(s, o_0, \mathbf{0})$ plus $(s^*, o^*, c)$ at $s^*$. On $B_1$, the witness $u \in B_{1,s^*,I^*}$ with $u_{-I^*} = p$ yields $(s^*, u+c) \in \Post_{a,o^*}(B_1)$ with $u+c \in B'_{1,s^*,I^*}$, so $Q_{I^*}(\Post_{a,o^*}(B_1)) = \mathrm{True}$. On $B_2$, any $v \in B_{2,s^*}$ with $v+c \preceq K$ and $(v+c)_i \ge 1$ on $I^*$ must have $v \in B_{2,s^*,I^*}$ and $v_j \le p_j$ for $j \notin I^*$, contradicting the choice of $p$; thus $Q_{I^*}(\Post_{a,o^*}(B_2)) = \mathrm{False}$.
For $W_1$ separation when $I^* = \emptyset$, $G \neq \emptyset$, and $B_1, B_2$ are supported on $S \setminus (G \cup F)$: pick $g \in G$, give every nonterminal $s$ the zero-cost edge $(g, o_0, \mathbf{0})$ (and self-loops on $G \cup F$), plus the non-goal self-loop $(s^*, o^*, c)$ at $s^*$. Then $\Post_{a,o^*}(B_1) = \{(s^*, K)\}$ fails $W_0$ (so $W_1(B_1) = \mathrm{False}$), while $\Post_{a,o^*}(B_2) = \emptyset$ and $\Post_{a,o_0}(B_2) \subseteq G \times \mathcal{U}_K$ (so $W_1(B_2) = \mathrm{True}$).
For $\famF_1$ without $Q_\emptyset$ when $K \neq \mathbf{0}$: if $I^* = \{i\}$, $Q_{\{i\}}$ separates directly; if $I^* = \emptyset$, $\Post_{a,o^*}(B_1)$ contains $(s^*, K)$ while $\Post_{a,o^*}(B_2) = \emptyset$, so $Q_{\{i\}}$ separates for any $i$ with $K_i \ge 1$.
For binary costs $\{0,1\}^m$: let $d = \max(1, \max_j c_j) \le \max(1, \max_j K_j)$ and define $d$ distinct actions $a_1, \dots, a_d$ with cost vectors $c^{(r)} \in \{0,1\}^m$ given by $c^{(r)}_j = \mathbf{1}[r \le c_j]$ for $r \in \{1,\dots,d\}$. Each action $a_r$ gives every $s \in S$ the zero-cost loop $(s, o_0, \mathbf{0})$ (satisfying Assumption~\ref{assump:progress}) and gives $s^*$ the transition $(s^*, o^*, c^{(r)})$. Note that $\sum_{r=1}^d c^{(r)} = c$ coordinatewise, and for every $1 \le t \le d$, the prefix sum $C^{(t)} = \sum_{r=1}^t c^{(r)}$ satisfies $\mathbf{0} \preceq C^{(t)} \preceq c$ coordinatewise. Let $\sigma_t = (a_1, o^*)\cdots(a_t, o^*)$. We prove by induction on $t \in \{1,\dots,d\}$ that for every belief $B$, $\Post_{\sigma_t}(B) = \{(s^*, u + C^{(t)}) : u \in B_{s^*},\; u + C^{(t)} \preceq K\}$. For $t = 1$, only $s^*$ emits $o^*$ under $a_1$, so $\Post_{a_1,o^*}(B) = \{(s^*, u + c^{(1)}) : u \in B_{s^*},\; u + c^{(1)} \preceq K\}$. For $t > 1$, by induction hypothesis $\Post_{\sigma_{t-1}}(B)$ is supported on $\{s^*\}$, and $(s^*, u + C^{(t-1)})$ survives $(a_t, o^*)$ iff $u + C^{(t-1)} \preceq K$ and $u + C^{(t-1)} + c^{(t)} = u + C^{(t)} \preceq K$. Since $c^{(t)} \succeq \mathbf{0}$, $u + C^{(t)} \preceq K$ already implies $u + C^{(t-1)} \preceq K$, completing the induction. Setting $t = d$ gives $\Post_{\sigma_d}(B) = \{(s^*, u + c) : u \in B_{s^*},\; u + c \preceq K\}$, which is identical to the single-step post-image above; hence $Q_{I^*}$ separates $\Post_{\sigma_d}(B_1)$ and $\Post_{\sigma_d}(B_2)$ in $d \le \max(1, \max_j K_j)$ steps.
Finally, restricting necessity to nonterminal beliefs is essential: take $S = G = \{g\}$, $F = \emptyset$, $m = 1$, $K_1 = 2$, and $B_1 = \{(g, 1)\}$, $B_2 = \{(g, 2)\}$. Because accounting freezes on $G \cup F$ (all transitions from $g$ stay in $g$ with cost $\mathbf{0}$), every word $\sigma$ either preserves both positive counts or empties both beliefs simultaneously, so all future $W_h$, $Q_\emptyset$, $Q_I$, $E_I$, and $\Uniq_i$ outputs agree forever across every contract in $\mathcal{K}_{\mathrm{prog}}$ (even if terminals emit multiple observations), whereas $M_\emptyset(B_{1,g}) = \{1\} \neq \{2\} = M_\emptyset(B_{2,g})$.

\medskip
\noindent\textbf{Part (4).} For $0 \le k < r$, pick $k+1$ active indices $I^* \subseteq P$ and a state $s \in S$. Let $B_{\mathrm{lo}} = \{(s, v) : v \in \{0,1\}^m,\; \sum_j v_j \le k,\; v \preceq K\}$ and $B_{\mathrm{hi}} = B_{\mathrm{lo}} \cup \{(s, \mathbf{1}_{I^*})\}$. For any $I \in \famF_k$: if $I \subseteq P$, then $\mathbf{1}_I \in B_{\mathrm{lo}}$ gives $M_I(B_{\mathrm{lo},s}) = \{\mathbf{0}_{-I}\} = M_I(B_{\mathrm{hi},s})$; if $I \not\subseteq P$, some $i \in I$ has $K_i = 0$, so $B_{\mathrm{lo},s,I} = B_{\mathrm{hi},s,I} = \emptyset$ and both frontiers are $\emptyset$. Hence $\Quot_{\famF_k}(B_{\mathrm{lo}}) = \Quot_{\famF_k}(B_{\mathrm{hi}})$, whereas $M_{I^*}(B_{\mathrm{lo},s}) = \emptyset \neq \{\mathbf{0}_{-I^*}\} = M_{I^*}(B_{\mathrm{hi},s})$. For $k \ge r$, every $I$ with $|I| > r$ contains an inactive coordinate ($K_i = 0$), so $M_I(B_s) = \emptyset$ identically and all levels $k \ge r$ coincide.
\end{proof}

\section{Exact Minimal Quotients for Singleton Exact Support and Unique Attribution}
\label{sec:scalar}

Theorem~\ref{thm:main}(3) proves that Level~1 ($\Quot_{\famF_1}$) is universally minimal for recovery plus \emph{marginal possible-fault} $\{Q_{\{i\}}\}_{i \in [m]}$. Because $\Uniq_i(B) \iff (B \neq \emptyset) \land \Def_i(B) \land \bigwedge_{j \neq i} \neg Q_{\{j\}}(B)$ and $E_{\{i\}}(B) \iff \exists s, \mathbf{0}_{-\{i\}} \in M_{\{i\}}(B_s)$, Level~1 is certainly \emph{sufficient} for both $\{E_{\{i\}}\}$ and $\{\Uniq_i\}$. Is Level~1 \emph{necessary}?

\paragraph{Universal refutation of Level-1 necessity for $\{E_{\{i\}}\}$ and $\{\Uniq_i\}$.}
Take any $K \neq \mathbf{0}$ (even at $m=2, K=(1,1)$) and single-state beliefs
\[
  B_1 = \{(s, \mathbf{0})\}, \qquad B_2 = \{(s, \mathbf{0}), (s, K)\}.
\]
Both share $M_\emptyset = \{\mathbf{0}\}$, so they agree on $W_h$ for all contracts and horizons. For any $i$ with $K_i \ge 1$, $M_{\{i\}}(B_{1,s}) = \emptyset \neq \{K_{-\{i\}}\} = M_{\{i\}}(B_{2,s})$, so $\Quot_{\famF_1}(B_1) \neq \Quot_{\famF_1}(B_2)$. Yet along any path with cumulative cost $C \in \mathcal{U}_K$: if $C \neq \mathbf{0}$, then $K + C \not\preceq K$, so $(s, K)$ is eliminated; if $C = \mathbf{0}$, then $(s, \mathbf{0})$ survives in both beliefs (ruling out $\Uniq_i$), while $K$ has $|\supp(K)| \ge 2$ whenever $r \ge 2$ (ruling out $E_{\{i\}}$; if $r=1$, $K$ is a singleton, where $E_{\{i\}}$ separates at $C=\mathbf{0}$ while $\Uniq_i$ still agrees). The two languages differ at $r = 1$. For $\{\Uniq_i\}$, the pair agrees for every $r \ge 1$, because $\mathbf{0}$ survives at $C = \mathbf{0}$. For $\{E_{\{i\}}\}$, it agrees only when $r \ge 2$; when $r = 1$, $K$ itself has support $\{k\}$ for the single active agent $k$, so $E_{\{k\}}(B_2) = \mathrm{True} \neq E_{\{k\}}(B_1)$. This is not accidental: by Theorem~\ref{thm:scalar}(4), when $r = 1$ the exact quotient for $W_h + \{E_{\{i\}}\}$ is Level~1 itself, so Level~1 is necessary there, whereas the exact quotient for $W_h + \{\Uniq_i\}$ is Level~0. Hence Level~1 is strictly finer than necessary for $W_h + \{\Uniq_i\}$ whenever $r \ge 1$, and for $W_h + \{E_{\{i\}}\}$ whenever $r \ge 2$.

We now construct the \emph{exact} minimal universal quotients for both query languages, showing that, apart from the case $r = 1$ for $\{E_{\{i\}}\}$, neither requires the projected $(m-1)$-dimensional antichains of Level~1: $O(m)$ scalars per state on top of Level~0 suffice.

\begin{definition}[Scalar Attribution Quotients $\Quot^{\mathrm{ex1}}$ and $\Quot^{\mathrm{uniq}}$]
\label{def:scalar}
For each state $s \in \pi_S(B)$ and agent $i \in [m]$:
\begin{enumerate}[leftmargin=1.5em]
  \item \textbf{Singleton Exact-Support Quotient $\Quot^{\mathrm{ex1}}(B)$:} Define the bit $e_{s,i}(B_s) = \mathbf{1}[\exists u \in B_s,\; \supp(u) = \{i\}] \in \{0,1\}$, and set
  \[
    \Quot^{\mathrm{ex1}}(B) = \bigl\{\bigl(s,\; M_\emptyset(B_s),\; (e_{s,1}(B_s),\dots,e_{s,m}(B_s))\bigr) : s \in \pi_S(B)\bigr\}.
  \]
  \item \textbf{Unique-Attribution Quotient $\Quot^{\mathrm{uniq}}(B)$:} Define the raw off-axis threshold
  \[
    \alpha_{s,i}(B_s) = \min\Bigl(\{u_i : u \in B_s,\; \exists j \neq i,\; u_j \ge 1\} \cup \{K_i + 1\}\Bigr) \in \{0, \dots, K_i + 1\},
  \]
  and its capped canonical value
  \[
    \tilde{\alpha}_{s,i}(B_s) =
    \begin{cases}
      0 & \text{if } K_i = 0, \\
      \min(\alpha_{s,i}(B_s), K_i) & \text{if } K_i \ge 1 \text{ and } \mathbf{0} \in B_s, \\
      \alpha_{s,i}(B_s) & \text{if } K_i \ge 1 \text{ and } \mathbf{0} \notin B_s.
    \end{cases}
  \]
  Set $\Quot^{\mathrm{uniq}}(B) = \bigl\{\bigl(s,\; M_\emptyset(B_s),\; (\tilde{\alpha}_{s,1}(B_s),\dots,\tilde{\alpha}_{s,m}(B_s))\bigr) : s \in \pi_S(B)\bigr\}$.
\end{enumerate}
\end{definition}

\begin{theorem}[Exactness, Universal Minimality, and Lattice Position of $\Quot^{\mathrm{ex1}}$ and $\Quot^{\mathrm{uniq}}$]
\label{thm:scalar}
Fix $(S, G, F, K)$ with $G \neq \emptyset$.
\begin{enumerate}[label=(\arabic*),leftmargin=1.8em]
  \item \textbf{Exact Commutation.} There exist explicit direct operators $\Post^{\mathrm{ex1}}_{a,o}$ and $\Post^{\mathrm{uniq}}_{a,o}$ such that for all beliefs $B \subseteq S \times \mathcal{U}_K$ (even without Assumption~\ref{assump:progress}) and all $a \in A, o \in O$,
  \begin{align*}
    \Quot^{\mathrm{ex1}}(\Post_{a,o}(B)) &= \Post^{\mathrm{ex1}}_{a,o}(\Quot^{\mathrm{ex1}}(B)), \\
    \Quot^{\mathrm{uniq}}(\Post_{a,o}(B)) &= \Post^{\mathrm{uniq}}_{a,o}(\Quot^{\mathrm{uniq}}(B)).
  \end{align*}
  \item \textbf{One-Step Universal Minimality for $W_h + \{E_{\{i\}}\}$.} For beliefs $B_1, B_2$ supported on nonterminal states $S \setminus (G \cup F)$, $B_1$ and $B_2$ agree on $W_h$ and all future $\{E_{\{i\}}\}_{i \in [m]}$ across $\mathcal{K}_{\mathrm{prog}}$ iff $\Quot^{\mathrm{ex1}}(B_1) = \Quot^{\mathrm{ex1}}(B_2)$, with one-step separation whenever they differ. (On terminal states, $S = G = \{g\}, K_1 = 2, \{(g,1)\}$ vs.\ $\{(g,2)\}$ shows necessity fails, even with $Q_\emptyset$ included.)
  \item \textbf{One-Step Universal Minimality for $W_h + \{\Uniq_i\}$.} For beliefs $B_1, B_2$ supported on nonterminal states $S \setminus (G \cup F)$, $B_1$ and $B_2$ agree on $W_h$ and all future $\{\Uniq_i\}_{i \in [m]}$ across $\mathcal{K}_{\mathrm{prog}}$ iff $\Quot^{\mathrm{uniq}}(B_1) = \Quot^{\mathrm{uniq}}(B_2)$, with one-step separation whenever they differ.
  \item \textbf{Lattice Position, Classified by $r$.} Write $X \preceq Y$ if $Y$ determines $X$, i.e.\ $Y(B_1) = Y(B_2)$ implies $X(B_1) = X(B_2)$ over the belief domain, and let $r = |\{i : K_i \ge 1\}|$. Over all beliefs whenever $S \neq \emptyset$ (and over nonterminal beliefs whenever $S \setminus (G \cup F) \neq \emptyset$), for every $K \in \Nz^m$, $\Quot_{\famF_0} \preceq \Quot^{\mathrm{ex1}} \preceq \Quot_{\famF_1}$ and $\Quot_{\famF_0} \preceq \Quot^{\mathrm{uniq}} \preceq \Quot_{\famF_1}$. Moreover:
  \begin{enumerate}[label=(\roman*),leftmargin=1.8em]
    \item if $r = 0$, then $\Quot_{\famF_0} = \Quot^{\mathrm{ex1}} = \Quot^{\mathrm{uniq}} = \Quot_{\famF_1}$;
    \item if $r = 1$, then $\Quot^{\mathrm{uniq}} = \Quot_{\famF_0}$ and $\Quot^{\mathrm{ex1}} = \Quot_{\famF_1}$, and Level~1 is strictly finer than Level~0; consequently Level~1 is sufficient on all beliefs and universally necessary on nonterminal starting beliefs for $W_h + \{E_{\{i\}}\}$ (necessity fails on terminal starts, e.g.\ $S = G = \{g\}, K_1 = 1, \{(g,0),(g,1)\}$ vs.\ $\{(g,1)\}$), while $\Quot^{\mathrm{uniq}} = \Quot_{\famF_0}$ is strictly coarser than Level~1;
    \item if $r = 2$, then $\Quot^{\mathrm{ex1}} \preceq \Quot^{\mathrm{uniq}}$, $\Quot^{\mathrm{uniq}}$ is strictly finer than $\Quot^{\mathrm{ex1}}$, and both are strictly finer than $\Quot_{\famF_0}$ and strictly coarser than $\Quot_{\famF_1}$;
    \item if $r \ge 3$, then $\Quot^{\mathrm{ex1}}$ and $\Quot^{\mathrm{uniq}}$ are incomparable, and both are strictly finer than $\Quot_{\famF_0}$ and strictly coarser than $\Quot_{\famF_1}$.
  \end{enumerate}
\end{enumerate}
\end{theorem}

\begin{proof}
\textbf{Part (1) --- Direct updates.} In both quotients, $M_\emptyset$ updates via the Level-0 rule of Theorem~\ref{thm:main}(1). Fix an incoming edge $(t,o,c) \in J(s,a)$ with nonempty feasible candidates $P = \{w+c : w \in M_\emptyset(B_s),\; w+c \preceq K\}$:
\begin{itemize}[leftmargin=1.2em]
  \item \emph{Update of $e_{t,i}$:} A vector $v = u+c \in B'_t$ has $\supp(v) = \{i\}$ iff either (i)~$c = \mathbf{0}$ and $\supp(u)=\{i\}$ (which holds iff $e_{s,i}(B_s) = 1$), or (ii)~$\supp(c) = \{i\}$ (so $c = c_i e_i$ with $c_i \ge 1$) and $u_j = 0$ for all $j \neq i$ with $u_i + c_i \le K_i$. Because any $w \preceq u$ also satisfies $w_j = 0$ ($\forall j \neq i$) and $w_i + c_i \le K_i$, condition~(ii) holds for some $u \in B_s$ iff it holds for some $w \in M_\emptyset(B_s)$. Taking the disjunction over all incoming $(s, (t,o,c))$ yields $e_{t,i}(B'_t)$ exactly.
  \item \emph{Update of $\tilde{\alpha}_{t,i}$ (for $K_i \ge 1$):} We compute an intermediate proxy $\hat{\alpha}_{t,i} \in \{0, \dots, K_i + 1\}$ by taking the minimum over all incoming edges $(s,(t,o,c))$ of:
    \begin{itemize}[leftmargin=1.2em]
      \item if $\exists j \neq i,\; c_j \ge 1$: every feasible $u+c$ already has $(u+c)_j \ge 1$, so the minimum $v_i$ is $\min_{v \in P} v_i$ (determined by $M_\emptyset(B_s)$ alone);
      \item if $\forall j \neq i,\; c_j = 0$ (so $c = c_i e_i$): feasibility $u + c_i e_i \preceq K$ is equivalent to $u_i + c_i \le K_i$, and $\exists j \neq i, (u+c)_j \ge 1 \iff \exists j \neq i, u_j \ge 1$, so the minimum is $\tilde{\alpha}_{s,i} + c_i$ if $\tilde{\alpha}_{s,i} + c_i \le K_i$, else $K_i + 1$.
    \end{itemize}
    Why does capping $\tilde{\alpha}_{s,i}$ at $K_i$ when $\mathbf{0} \in B_s$ preserve commutation? If $\mathbf{0} \in B_s$ and $\alpha_{s,i} \in \{K_i, K_i+1\}$, then: (i)~if $\exists j \neq i, c_j \ge 1$, $\tilde{\alpha}_{s,i}$ is unused; (ii)~if $c = c_i e_i$ with $c_i \ge 1$, both $K_i + c_i > K_i$ and $(K_i+1) + c_i > K_i$, so both contribute $K_i + 1$; (iii)~if $c = \mathbf{0}$, then $\mathbf{0} \in B'_t$, so after re-capping at $K_i$ in $B'_t$, both $K_i$ and $K_i+1$ map to $K_i$. Taking the minimum over incoming edges yields $\hat{\alpha}_{t,i}$ (which can equal $K_i$ when raw $\alpha_{t,i}(B'_t) = K_i+1$ only if $\mathbf{0} \in B'_t$, e.g.\ at $K=(1,1)$ with $B_s=\{\mathbf{0}\}$ and a zero-cost edge), and capping $\hat{\alpha}_{t,i}$ at $K_i$ when $\mathbf{0} \in M_\emptyset(B'_t)$ gives $\tilde{\alpha}_{t,i}(B'_t)$ exactly.
\end{itemize}

\medskip
\noindent\textbf{Part (2).} Sufficiency: $E_{\{i\}}(B) \iff \exists s \in \pi_S(B),\; e_{s,i}(B_s) = 1$, and $W_h$ depends only on $M_\emptyset$. Necessity: if $\Quot^{\mathrm{ex1}}(B_1) \neq \Quot^{\mathrm{ex1}}(B_2)$, any $M_\emptyset$ difference is separated in one step by $W_1$ (Theorem~\ref{thm:main}(3)). If $M_\emptyset$ agrees everywhere, some $(s^*, i^*)$ has $e_{s^*,i^*}(B_{1,s^*}) \neq e_{s^*,i^*}(B_{2,s^*})$; adding $(s^*, o^*, \mathbf{0})$ alongside honest $(s, o_0, \mathbf{0})$ loops isolates $s^*$ and separates $E_{\{i^*\}}$ in one step.

\medskip
\noindent\textbf{Part (3).} Sufficiency: for $K_i \ge 1$, $\Uniq_i(B)$ holds iff $B \neq \emptyset$ and for every $s \in \pi_S(B)$, $\mathbf{0} \notin M_\emptyset(B_s)$ and $\tilde{\alpha}_{s,i}(B_s) = K_i + 1$ (since $\mathbf{0} \notin B_s \implies \tilde{\alpha}_{s,i} = \alpha_{s,i}$, and $\alpha_{s,i} = K_i+1$ means no vector in $B_s$ has any $u_j \ge 1$ for $j \neq i$).
Necessity: any $M_\emptyset$ difference is separated in one step by $W_1$. If $M_\emptyset$ agrees everywhere, WLOG there exist $s^*, i^*$ (with $K_{i^*} \ge 1$) such that $a_1 = \tilde{\alpha}_{s^*,i^*}(B_{1,s^*}) < \tilde{\alpha}_{s^*,i^*}(B_{2,s^*}) = a_2$. Let $m_i = \min_{w \in M_\emptyset(B_{1,s^*})} w_i$ (common to both beliefs), and note $m_i \le a_1$. Set $c_i = K_{i^*} - a_1 \in \{0, \dots, K_{i^*} - m_i\}$ and $c = c_i e_{i^*}$.
\begin{itemize}[leftmargin=1.2em]
  \item If $\mathbf{0} \in B_{1,s^*}$ (and hence $\mathbf{0} \in B_{2,s^*}$), then $a_1 < a_2 \le K_{i^*}$, so $c_i = K_{i^*} - a_1 \ge 1$; thus no survivor on $o^*$ is $\mathbf{0}$.
  \item If $\mathbf{0} \notin B_{1,s^*}$ (and $\mathbf{0} \notin B_{2,s^*}$), then $a_1 < a_2 \le K_{i^*} + 1$, so $c_i \ge 0$ and no survivor is $\mathbf{0}$.
\end{itemize}
Add $(s^*, o^*, c)$ alongside $(s, o_0, \mathbf{0})$ loops. Since $m_i + c_i \le K_{i^*}$, both $\Post_{a,o^*}(B_1)$ and $\Post_{a,o^*}(B_2)$ are nonempty. In $B_1$, $\alpha_{s^*,i^*}(B_{1,s^*}) = a_1$ and $a_1 + c_i = K_{i^*} \le K_{i^*}$, so an off-axis vector survives and $\Uniq_{i^*}(\Post_{a,o^*}(B_1)) = \mathrm{False}$. In $B_2$, $\alpha_{s^*,i^*}(B_{2,s^*}) \ge a_2 > a_1$, so $\alpha_{s^*,i^*}(B_{2,s^*}) + c_i > K_{i^*}$: no off-axis vector survives and $\Uniq_{i^*}(\Post_{a,o^*}(B_2)) = \mathrm{True}$.

\medskip
\noindent\textbf{Part (4).} All four quotients are computed state by state, so it is enough to compare single-state beliefs; a witness pair on one state extends to any belief by adding the same pairs on other states. A coordinate $i$ with $K_i = 0$ satisfies $u_i = 0$ for every $u$, so $e_{s,i} = 0$, $\tilde{\alpha}_{s,i} = 0$, $M_{\{i\}}(B_s) = \emptyset$, and inactive coordinates play no role below. Let $P = \{i : K_i \ge 1\}$.

\emph{Order relations for every $K$.} Both quotients contain $M_\emptyset$, so both refine $\Quot_{\famF_0}$. Both are determined by $\Quot_{\famF_1}$: $e_{s,i} = \mathbf{1}[\mathbf{0}_{-\{i\}} \in M_{\{i\}}(B_s)]$; $\mathbf{0} \in B_s$ iff $\mathbf{0} \in M_\emptyset(B_s)$; and $\alpha_{s,i} = \min\bigl(\{p_i : j \neq i,\; p \in M_{\{j\}}(B_s)\} \cup \{K_i + 1\}\bigr)$, because $u$ is off-axis for $i$ iff $u \in B_{s,\{j\}}$ for some $j \neq i$, and among such $u$ the smallest $u_i$ is attained at a projected minimum.

\emph{Case $r = 0$.} Every vector is $\mathbf{0}$, so $B_s \in \{\emptyset, \{\mathbf{0}\}\}$ is determined by $\pi_S(B)$, which $M_\emptyset$ records. All four quotients coincide.

\emph{Case $r = 1$.} Let $P = \{k\}$. Every $u$ has $\supp(u) \subseteq \{k\}$. No vector is off-axis for $k$, so $\alpha_{s,k} = K_k + 1$ and $\tilde{\alpha}_{s,k} = K_k$ if $\mathbf{0} \in B_s$ and $K_k + 1$ otherwise; this is read off from $M_\emptyset$. Hence $\Quot^{\mathrm{uniq}} = \Quot_{\famF_0}$. For $\Quot^{\mathrm{ex1}}$: every nonzero vector has support $\{k\}$, so $e_{s,k} = 1$ iff $B_{s,\{k\}} \neq \emptyset$ iff $M_{\{k\}}(B_s) \neq \emptyset$. Moreover every vector in $B_{s,\{k\}}$ projects to $\mathbf{0}_{-\{k\}}$, so $M_{\{k\}}(B_s) \in \{\emptyset, \{\mathbf{0}_{-\{k\}}\}\}$. Hence $\Quot^{\mathrm{ex1}} = \Quot_{\famF_1}$. The pair $\{(s,\mathbf{0})\}$ and $\{(s,\mathbf{0}), (s,K)\}$ has $M_\emptyset = \{\mathbf{0}\}$ on both, while $e_{s,k} = 0$ on the first and $1$ on the second; so Level~1 is strictly finer than Level~0.

\emph{Case $r = 2$.} Let $P = \{i, j\}$. A vector $u$ is off-axis for $j$ with $u_j = 0$ iff $u_i \ge 1$ and $u_j = 0$, iff $\supp(u) = \{i\}$. Hence $\alpha_{s,j} = 0$ iff $e_{s,i} = 1$. Also $\tilde{\alpha}_{s,j} = 0$ iff $\alpha_{s,j} = 0$: the cap is inactive because $K_j \ge 1$, and $\min(\alpha_{s,j}, K_j) = 0$ iff $\alpha_{s,j} = 0$. Symmetrically, $\tilde{\alpha}_{s,i} = 0$ iff $e_{s,j} = 1$. So $\Quot^{\mathrm{uniq}}$ determines both bits, i.e.\ $\Quot^{\mathrm{ex1}} \preceq \Quot^{\mathrm{uniq}}$. For strictness, write vectors in the active coordinates $(i,j)$ and pad with zeros elsewhere. If $\max(K_i, K_j) \ge 2$, assume $K_i \ge 2$ and take $B_1 = \{(s,\mathbf{0}), (s, e_i + e_j)\}$ and $B_2 = \{(s,\mathbf{0}), (s, 2e_i + e_j)\}$. Both have $M_\emptyset = \{\mathbf{0}\}$ and both bits $0$, since the nonzero vectors have support $\{i,j\}$. But $\tilde{\alpha}_{s,i} = 1$ on $B_1$ and $2$ on $B_2$, because $\mathbf{0} \in B_s$ and $2 \le K_i$. If $K_i = K_j = 1$, take $B_1 = \{(s,e_i)\}$ and $B_2 = \{(s,e_i), (s, e_i + e_j)\}$. Both have $M_\emptyset = \{e_i\}$ and bits $(1,0)$. Since $\mathbf{0} \notin B_s$, $\tilde{\alpha}_{s,i} = \alpha_{s,i}$, which is $K_i + 1 = 2$ on $B_1$ and $1$ on $B_2$. So $\Quot^{\mathrm{ex1}}$ does not determine $\Quot^{\mathrm{uniq}}$.

\emph{Case $r \ge 3$.} Let $i, j, k$ be distinct active agents.
$\Quot^{\mathrm{uniq}}$ does not determine $\Quot^{\mathrm{ex1}}$: let $B_1 = \{(s,\mathbf{0}), (s,e_j), (s,e_k)\}$ and $B_2 = B_1 \cup \{(s,e_i)\}$. Both have $M_\emptyset = \{\mathbf{0}\}$. For every active $\ell$, $B_1$ contains a unit vector $e_{\ell'}$ with $\ell' \neq \ell$, which is off-axis for $\ell$ with coordinate $\ell$ equal to $0$; hence $\tilde{\alpha}_{s,\ell} = 0$ on both beliefs. But $e_{s,i} = 0$ on $B_1$ and $1$ on $B_2$.
$\Quot^{\mathrm{ex1}}$ does not determine $\Quot^{\mathrm{uniq}}$: let $B_1 = \{(s,e_i)\}$ and $B_2 = \{(s,e_i), (s, e_i + e_j)\}$. Both have $M_\emptyset = \{e_i\}$, $e_{s,i} = 1$, and all other bits $0$. Since $\mathbf{0} \notin B_s$, $\tilde{\alpha}_{s,i} = \alpha_{s,i}$, which equals $K_i + 1$ on $B_1$ (no off-axis vector) and $1$ on $B_2$.

\emph{Strictness against $\Quot_{\famF_0}$ and $\Quot_{\famF_1}$ for $r \ge 1$.} For $\Quot^{\mathrm{ex1}}$ and $r \ge 1$: $\{(s,\mathbf{0})\}$ and $\{(s,\mathbf{0}), (s,e_k)\}$, with $k$ active, share $M_\emptyset = \{\mathbf{0}\}$ but differ in $e_{s,k}$. For $\Quot^{\mathrm{uniq}}$ and $r \ge 2$: $\{(s,\mathbf{0})\}$ and $\{(s,\mathbf{0}), (s,e_j)\}$ share $M_\emptyset$, but $\tilde{\alpha}_{s,i} = K_i$ on the first and $0$ on the second, for an active $i \neq j$. For strict coarseness below $\Quot_{\famF_1}$ and $r \ge 2$: $\{(s,\mathbf{0})\}$ and $\{(s,\mathbf{0}), (s,K)\}$ share $M_\emptyset = \{\mathbf{0}\}$; $|\supp(K)| = r \ge 2$, so all bits are $0$ on both; $\tilde{\alpha}_{s,\ell} = K_\ell$ on both for active $\ell$, since $K$ is off-axis for $\ell$ with coordinate $\ell$ equal to $K_\ell$; but $M_{\{i\}} = \emptyset$ on the first and $\{K_{-\{i\}}\} \neq \emptyset$ on the second. For $r = 1$ the statements of (ii) follow from the equalities above.
\qedhere
\end{proof}

\begin{remark}[$\{\Uniq_i\}$ without $W_h$]
If a coordinator needs $\{\Uniq_i\}_{i \in [m]}$ \emph{alone} without $W_h$, Level~0 ($M_\emptyset$) and the exact $\{\Uniq_i\}$-only equivalence are incomparable (so $M_\emptyset$ is neither necessary nor sufficient on its own): at $K=(2,2)$, $\{(s,(1,1))\}$ and $\{(s,(1,2))\}$ have different $M_\emptyset$ yet both yield $\Uniq_i = \mathrm{False}$ forever, whereas $\{(s,(1,0))\}$ and $\{(s,(1,0)),(s,(1,1))\}$ share $M_\emptyset = \{(1,0)\}$ yet disagree on $\Uniq_1$. Theorem~\ref{thm:scalar}(3) gives the exact minimal state (on nonterminal starting beliefs) for the joint recovery-and-unique-attribution problem.
\end{remark}

\section{Fixed-Contract Realization and Complexity Classification}
\label{sec:complexity}

Theorems~\ref{thm:main} and~\ref{thm:scalar} establish universal minimality by constructing a tailored separating contract for each pair of distinct beliefs. Two natural questions follow: (i)~does any \emph{single fixed} small contract already force the full universal quotient, and (ii)~what is the computational complexity of deciding whether a winning recovery (or recovery-and-attribution) strategy exists for a given contract and budget vector $K$?

\subsection{Fixed-Contract Realization of Universal Minimality}

\begin{proposition}[Fixed-Contract Realization]
\label{prop:fixed}
Fix finite $(S, G, F, K)$ with $G \neq \emptyset$ and $|O| \ge 2$ (containing distinct $o_0, o^*$). Write $N = |S|$, $d = |S \setminus (G \cup F)|$, and $r = |P|$ where $P = \{j \in [m] : K_j \ge 1\}$. There exists a \emph{single fixed} contract $\mathcal{C}_{\mathrm{univ}} \in \mathcal{K}_{\mathrm{prog}}$ with transition costs in $\{0,1\}^m \cap \mathcal{U}_K$, $|A| = m + d \le m + N$ actions, $|O| = 2$ observations, and explicit transition relation size $|J| = N(m + d) + d(r + 1) = \Theta(N(m + d)) = O(N(N + m))$ (depending on $K$ only through $P$, and attaining $\Theta(N(N+m))$ when $d = \Theta(N)$), whose induced Myhill--Nerode equivalence on beliefs supported on nonterminal states $S \setminus (G \cup F)$---testing $W_h(\Post_\sigma(B))$ for every finite action--observation word $\sigma \in (A \times O)^*$ (including words yielding $\emptyset$, under the empty-belief convention $W_0(\emptyset) = \mathrm{True}$) and all $h \ge 0$ (indeed $h = 0$ already suffices for Level-0 separation), together with the respective attribution queries---coincides exactly with:
\begin{enumerate}[label=(\roman*),leftmargin=1.8em]
  \item $\Quot_{\famF}$ for the query language $W_h + \{Q_I\}_{I \in \famF}$ (for every downward-closed $\famF$);
  \item $\Quot^{\mathrm{ex1}}$ for $W_h + \{E_{\{i\}}\}_{i \in [m]}$;
  \item $\Quot^{\mathrm{uniq}}$ for $W_h + \{\Uniq_i\}_{i \in [m]}$.
\end{enumerate}
\end{proposition}

\begin{proof}
Pick $g \in G$ and define $\mathcal{C}_{\mathrm{univ}}$ with action set $A = \{\mathrm{inc}_1, \dots, \mathrm{inc}_m\} \cup \{\mathrm{iso}_{s^*} : s^* \in S \setminus (G \cup F)\}$ and observations $\{o_0, o^*\}$:
\begin{itemize}[leftmargin=1.5em]
  \item For every terminal state $s \in G \cup F$ and every action $a \in A$, the only transition is the zero-cost self-loop $(s, o_0, \mathbf{0})$ (preserving terminal freeze).
  \item For each $j \in [m]$ and nonterminal $s \in S \setminus (G \cup F)$, action $\mathrm{inc}_j$ has $(s, o_0, \mathbf{0})$, plus $(s, o^*, e_j)$ \emph{if and only if} $K_j \ge 1$ (for inactive $K_j = 0$, $\mathrm{inc}_j$ has only the zero-cost baseline, ensuring all costs lie in $\{0,1\}^m \cap \mathcal{U}_K$).
  \item For each $s^* \in S \setminus (G \cup F)$ and nonterminal $s \in S \setminus (G \cup F)$, action $\mathrm{iso}_{s^*}$ has the zero-cost edge $(g, o_0, \mathbf{0})$, plus the zero-cost self-loop $(s^*, o^*, \mathbf{0})$ at $s = s^*$.
\end{itemize}
Every $(s, a) \in S \times A$ has a zero-cost transition on $o_0$, so $\mathcal{C}_{\mathrm{univ}} \in \mathcal{K}_{\mathrm{prog}}$. Counting transitions explicitly: there are $N(m+d)$ zero-cost $o_0$ baseline transitions (one per $(s,a) \in S \times A$), $dr$ active increment transitions $(s, o^*, e_j)$ ($s \in S \setminus (G \cup F)$, $j \in P$), and $d$ isolation transitions $(s^*, o^*, \mathbf{0})$ ($s^* \in S \setminus (G \cup F)$), giving $|J| = N(m + d) + d(r + 1) = \Theta(N(m+d)) = O(N(N+m))$ (for example, $2N+2$ when $m = d = r = 1$, and $\Theta(N(N+m))$ when $d = \Theta(N)$).
Soundness ($\Quot(B_1) = \Quot(B_2) \implies B_1 \equiv_{\mathcal{C}_{\mathrm{univ}}} B_2$) holds immediately from exact commutation and query preservation in Theorems~\ref{thm:main} and~\ref{thm:scalar}.

For necessity, for any $c \in \mathcal{U}_K$ (which necessarily has $c_j = 0$ whenever $K_j = 0$), let $\sigma(c)$ be the action--observation word repeating $(\mathrm{inc}_j, o^*)$ exactly $c_j$ times for each $j \in P$ (length $\sum_j c_j \le \sum_j K_j$). Because every pair in $B$ is supported on $S \setminus (G \cup F)$, $\mathrm{inc}_j$ adds $e_j$ to every nonterminal state on $o^*$, and every prefix sum of $\sigma(c)$ is bounded above by $c$, induction on the length of $\sigma(c)$ yields
\[
  \Post_{\sigma(c)}(B) = \bigl\{(s, u + c) : (s, u) \in B,\; u + c \preceq K\bigr\}.
\]
Appending $(\mathrm{iso}_{s^*}, o^*)$ isolates $s^* \in S \setminus (G \cup F)$ (total word length at most $1 + \sum_j K_j$):
\[
  \Post_{\sigma(c) \cdot (\mathrm{iso}_{s^*}, o^*)}(B) = \bigl\{(s^*, u + c) : u \in B_{s^*},\; u + c \preceq K\bigr\}.
\]
This post-image is identical to the single-step separating post-image used in the proofs of Theorem~\ref{thm:main}(3) and Theorem~\ref{thm:scalar}(2)--(3). Specifically:
\begin{itemize}[leftmargin=1.5em]
  \item \emph{Level-0 difference ($M_\emptyset(B_{1,s^*}) \neq M_\emptyset(B_{2,s^*})$):} Swapping $B_1, B_2$ if needed, pick $p \in M_\emptyset(B_{1,s^*})$ not dominated by any $q \in M_\emptyset(B_{2,s^*})$ and set $c = K - p \in \mathcal{U}_K$. After $\sigma(c)\cdot(\mathrm{iso}_{s^*}, o^*)$, $\Post_{\sigma(c)\cdot(\mathrm{iso}_{s^*}, o^*)}(B_1) = \{(s^*, K)\} \neq \emptyset$ (nonterminal $s^* \notin G$, so $W_0 = \mathrm{False}$), whereas $\Post_{\sigma(c)\cdot(\mathrm{iso}_{s^*}, o^*)}(B_2) = \emptyset$ (so $W_0 = \mathrm{True}$ by the empty-belief convention). (Testing $W_1$ after $\sigma(c)$ alone does \emph{not} separate in a multi-action contract: e.g.\ with nonterminals $\{x,y,z\}$, $K=(1)$, $B_1=\{(x,0),(y,0)\}$, $B_2=\{(x,1),(y,0)\}$, after $(\mathrm{inc}_1, o^*)$ both posteriors satisfy $W_1$ via $\mathrm{iso}_z$; by contrast, the tailored contracts of Theorems~\ref{thm:main}(3) and~\ref{thm:scalar}(2)--(3) have only one action, so $W_1$ separates there. Appending $(\mathrm{iso}_{s^*}, o^*)$ and testing $W_0$ repairs every Level-0 difference in all three languages.)
  \item \emph{Projected difference ($\Quot_{\famF}(B_1) \neq \Quot_{\famF}(B_2)$ at $(s^*, I^*, p)$ with $I^* \neq \emptyset$):} Choosing $c_i = 0$ ($i \in I^*$) and $c_j = K_j - p_j$ ($j \notin I^*$) separates $B_1, B_2$ via $Q_{I^*}$ after $\sigma(c)\cdot(\mathrm{iso}_{s^*}, o^*)$.
  \item \emph{Singleton-support difference ($\Quot^{\mathrm{ex1}}$ with equal $M_\emptyset$ and $e_{s^*,i}(B_1) \neq e_{s^*,i}(B_2)$):} Choosing $c = \mathbf{0}$ and applying $(\mathrm{iso}_{s^*}, o^*)$ separates via $E_{\{i\}}$.
  \item \emph{Off-axis threshold difference ($\Quot^{\mathrm{uniq}}$ with equal $M_\emptyset$ and $\tilde{\alpha}_{s^*,i}(B_1) < \tilde{\alpha}_{s^*,i}(B_2)$):} Choosing $c = (K_i - \tilde{\alpha}_{s^*,i}(B_1)) e_i \in \mathcal{U}_K$ separates via $\Uniq_i$ after $\sigma(c)\cdot(\mathrm{iso}_{s^*}, o^*)$.
\end{itemize}
Thus no quotient strictly coarser than the universal quotient is sound even for the single fixed contract $\mathcal{C}_{\mathrm{univ}}$.
\end{proof}

\subsection{Belief-Game Semantics and Complexity Classification}

We formalize the unbounded-horizon strategy-existence problems directly on the belief game over $2^{S \times \mathcal{U}_K}$. For a target belief set $\mathcal{T} \subseteq 2^{S \times \mathcal{U}_K}$, define the controllable predecessor $\mathrm{CPre}$ and winning set $\mathrm{Win}(\mathcal{T})$ as the least fixed point
\begin{align*}
  X_0 &= \mathcal{T}, \\
  X_{k+1} &= X_k \cup \Bigl\{B \subseteq S \times \mathcal{U}_K : \pi_S(B) \cap F = \emptyset \land \exists a \in A,\; \bigcup_{o \in O} \Post_{a,o}(B) \neq \emptyset \\
  &\qquad\qquad\qquad\qquad \land \forall o \in O,\; \bigl(\Post_{a,o}(B) \neq \emptyset \implies \Post_{a,o}(B) \in X_k\bigr)\Bigr\},
\end{align*}
with $\mathrm{Win}(\mathcal{T}) = \bigcup_{k \ge 0} X_k$. Notice that starting at $X_0 = \mathcal{T}$ permits further observations at all-goal beliefs that do not yet satisfy an attribution target. We study three decision problems, given $(\mathcal{C}, K, B_0)$ with $B_0$ specified explicitly:
\begin{itemize}[leftmargin=1.5em]
  \item \textbf{$\mathrm{Rec}_\infty$:} Is $B_0 \in \mathrm{Win}(\mathcal{T}_{\mathrm{Rec}})$, where $\mathcal{T}_{\mathrm{Rec}} = \{B : \pi_S(B) \subseteq G\}$? (Equivalently, $\exists h \in \Nz,\; W_h(B_0) = \mathrm{True}$.)
  \item \textbf{$\mathrm{RecEx1}_\infty$:} Is $B_0 \in \mathrm{Win}(\mathcal{T}_{\mathrm{Ex1}})$, where $\mathcal{T}_{\mathrm{Ex1}} = \{B : \pi_S(B) \subseteq G \land \bigvee_{i \in [m]} E_{\{i\}}(B)\}$?
  \item \textbf{$\mathrm{RecUniq}_\infty$:} Is $B_0 \in \mathrm{Win}(\mathcal{T}_{\mathrm{Uniq}})$, where $\mathcal{T}_{\mathrm{Uniq}} = \{B : \pi_S(B) \subseteq G \land \bigvee_{i \in [m]} \Uniq_i(B)\}$?
\end{itemize}

\paragraph{Progress versus aggregate-enabling semantics.}
The distinction between Assumption~\ref{assump:progress} ($\mathcal{K}_{\mathrm{prog}}$) and general contracts is decisive for deadlock semantics:
\begin{itemize}[leftmargin=1.5em]
  \item Under \emph{Assumption~\ref{assump:progress} ($\mathcal{K}_{\mathrm{prog}}$)}, every pair $(s,u) \in B$ has a feasible zero-cost outgoing edge under every action~$a$, so no concrete hidden play can deadlock; $\mathrm{Win}(\mathcal{T})$ coincides with standard sure-winning finite-horizon strategy existence over all concrete plays.
  \item For \emph{general contracts} (without Assumption~\ref{assump:progress}), $\mathrm{CPre}$ uses \emph{aggregate enabling} ($\bigcup_o \Post_{a,o}(B) \neq \emptyset$): individual hidden pairs $(s,u) \in B$ whose outgoing transitions all exceed $K$ (or are absent) are pruned from the belief rather than causing a loss. For example, at $m=1, K_1=1, B_0=\{(x,1),(y,1)\}$ with a single action sending $x \to g$ at cost~$1$ and $y \to g$ at cost~$0$ on the same observation~$o$, $\Post_{a,o}(B_0) = \{(g,1)\} \in \mathcal{T}_{\mathrm{Rec}}$ wins the belief game even though the concrete run from $(x,1)$ deadlocks.
\end{itemize}

\begin{lemma}[Support-Preservation Obstruction under Progress]
\label{lem:progress-obs}
Let $\mathcal{C} \in \mathcal{K}_{\mathrm{prog}}$ satisfy Assumption~\ref{assump:progress}, and let $B_0$ be any initial belief. For every coordinator strategy and every $(s_0, u_0) \in B_0$, there exists a realized action--observation word $\sigma \in (A \times O)^*$ of arbitrary finite length consistent with the strategy such that $(t, u_0) \in \Post_\sigma(B_0)$ for some $t \in S$. Consequently, if $B_0$ contains any $(s_0, u_0)$ with $|\supp(u_0)| \neq 1$ (in particular, if $\mathbf{0} \in B_{0,s_0}$), then $B_0 \notin \mathrm{Win}(\mathcal{T}_{\mathrm{Uniq}})$ under Assumption~\ref{assump:progress}.
\end{lemma}

\begin{proof}
By induction on step $k$: given $(s_k, u_k) \in B_k$ with $u_k = u_0 \preceq K$ and the strategy's chosen action $a_k$, Assumption~\ref{assump:progress} guarantees a zero-cost transition $(s_{k+1}, o_k, \mathbf{0}) \in J(s_k, a_k)$. Since $u_0 + \mathbf{0} = u_0 \preceq K$, $(s_{k+1}, u_0) \in \Post_{a_k, o_k}(B_k)$. Along this observation branch, every belief $B_k$ contains a pair with spent vector $u_0$. If $|\supp(u_0)| \neq 1$, then $\Uniq_i(B_k) = \mathrm{False}$ for every $i \in [m]$ and every $k \ge 0$, so $B_0 \notin \mathrm{Win}(\mathcal{T}_{\mathrm{Uniq}})$.
\end{proof}

\begin{remark}[Trace Evaluation versus Universal Forcing]
\label{rem:trace-vs-force}
Lemma~\ref{lem:progress-obs} does \emph{not} affect Theorems~\ref{thm:rect}--\ref{thm:scalar}, because those theorems analyze exact query evaluation $\Uniq_i(\Post_\sigma(B))$ along individual realized traces $\sigma$ (and one-step separation on a single observation $o^*$), not universal forcing of $\Uniq_i$ across all feasible observations. Below, Theorem~\ref{thm:complexity} studies $\mathrm{Rec}_\infty$ and $\mathrm{RecEx1}_\infty$ over $\mathcal{K}_{\mathrm{prog}}$ and $\mathrm{RecUniq}_\infty$ over general contracts (aggregate enabling), while Theorem~\ref{thm:recuniq-prog} shows that imposing Assumption~\ref{assump:progress} on $\mathrm{RecUniq}_\infty$ collapses its complexity to \textsc{EXPTIME}-complete even with variable $m$ and binary caps.
\end{remark}

\begin{theorem}[Complexity Classification across Budget and Encoding Regimes]
\label{thm:complexity}
Consider contracts $\mathcal{C} = (S, G, F, A, O, K, J)$ with $B_0$ given explicitly, where $\mathrm{Rec}_\infty$ and $\mathrm{RecEx1}_\infty$ are over $\mathcal{K}_{\mathrm{prog}}$ (Assumption~\ref{assump:progress}) and $\mathrm{RecUniq}_\infty$ is over general contracts (aggregate enabling):
\begin{enumerate}[label=(\arabic*),leftmargin=1.8em]
  \item \textbf{Single active agent ($m = 1$, binary-encoded $K_1$ and binary-encoded integer transition costs):} $\mathrm{Rec}_\infty$, $\mathrm{RecEx1}_\infty$, and $\mathrm{RecUniq}_\infty$ are \textsc{EXPTIME}-complete.
  \item \textbf{Fixed $m \ge 1$, unary-encoded $K$ (and unary-encoded integer transition costs):} $\mathrm{Rec}_\infty$, $\mathrm{RecEx1}_\infty$, and $\mathrm{RecUniq}_\infty$ are \textsc{EXPTIME}-complete.
  \item \textbf{Two agents ($m = 2$, binary-encoded $K = (K_1, K_2)$ and binary-encoded integer transition costs):} $\mathrm{Rec}_\infty$, $\mathrm{RecEx1}_\infty$, and $\mathrm{RecUniq}_\infty$ are \textsc{2EXPTIME}-complete.
  \item \textbf{Variable $m$ (part of the input), unit caps $K = (1,\dots,1) \in \{0,1\}^m$ and $\{0,1\}^m$-valued transition costs:} $\mathrm{Rec}_\infty$, $\mathrm{RecEx1}_\infty$, and $\mathrm{RecUniq}_\infty$ are \textsc{2EXPTIME}-complete.
\end{enumerate}
\end{theorem}

\begin{proof}
Let $N_{\mathrm{in}}$ denote the input bit-length of $(\mathcal{C}, K, B_0)$.

\medskip
\noindent\textbf{Upper bounds.}
For any finite information-state quotient $\mathcal{Q}$ that commutes with $\Post_{a,o}$ and determines emptiness ($Q_\emptyset$, i.e.\ whether $B = \emptyset$), membership in $\mathcal{T}$, and avoidance of $F$, deciding $B_0 \in \mathrm{Win}(\mathcal{T})$ reduces to computing the least fixed point $\mathrm{Win}(\mathcal{T}_{\mathcal{Q}})$ on $\mathcal{Q}$ (determining $Q_\emptyset$ is essential because $\mathrm{CPre}$ requires $\bigcup_o \Post_{a,o}(B) \neq \emptyset$ and quantifies over observations $o$ with $\Post_{a,o}(B) \neq \emptyset$; all quotients used below determine $Q_\emptyset$). Using predecessor lists and per-$(q,a)$ counts of remaining non-winning successors, the fixed point is computed in time linear in the quotient transition graph size, i.e.\ $O(|\mathcal{Q}| \cdot |A| \cdot |O| \cdot T_{\mathrm{step}})$ (with $T_{\mathrm{step}}$ the cost of one quotient update).
\begin{itemize}[leftmargin=1.5em]
  \item \emph{Case (1) ($m=1$, binary $K_1$):} Every nonempty $M_\emptyset(B_s)$ is a singleton $\{\min B_s\}$. By Theorems~\ref{thm:l0} and~\ref{thm:scalar}(4)(i)--(ii), $\Quot_{\famF_0}$ (and $\Quot^{\mathrm{uniq}} = \Quot_{\famF_0}$, handling $K_1 = 0$ via Theorem~\ref{thm:scalar}(4)(i) and empty beliefs directly) has $|\mathcal{Q}| = (K_1 + 2)^{|S|} = 2^{|S|\log_2(K_1+2)} = 2^{\mathrm{poly}(N_{\mathrm{in}})}$. For $\mathrm{RecEx1}_\infty$, $\Quot^{\mathrm{ex1}}$ adds one bit $e_{s,1}$ per state, giving $|\mathcal{Q}| \le 2^{|S|}(K_1 + 2)^{|S|} = 2^{\mathrm{poly}(N_{\mathrm{in}})}$. Each update runs in $\mathrm{poly}(N_{\mathrm{in}})$ time, placing all three problems in \textsc{EXPTIME}.
  \item \emph{Case (2) (fixed $m$, unary $K$):} $|S \times \mathcal{U}_K| = |S|\prod_{i=1}^m (K_i + 1) = \mathrm{poly}(N_{\mathrm{in}})$, so the full belief space has size $2^{\mathrm{poly}(N_{\mathrm{in}})}$, placing all three problems in \textsc{EXPTIME}.
  \item \emph{Cases (3) and (4) ($m=2$ binary $K$, or variable $m$ with $K = \mathbf{1}^m$):} $|S \times \mathcal{U}_K| = |S|\prod_{i=1}^m (K_i + 1) \le 2^{\mathrm{poly}(N_{\mathrm{in}})}$, so the full belief space has size $2^{2^{\mathrm{poly}(N_{\mathrm{in}})}}$, placing all three problems in \textsc{2EXPTIME}.
\end{itemize}

\medskip
\noindent\textbf{Lower bounds for Cases (1) and (2) (\textsc{EXPTIME}-hardness).}
By Chatterjee et al.~\cite{chatterjee2007omega} (Theorem~5.2; originally Reif~\cite{reif1984complexity}), deciding sure reachability in imperfect-information games is \textsc{EXPTIME}-hard. Encoding observed successor labels on incoming edges, absorbing observed targets into $G$, and assigning zero costs everywhere (with $K = \mathbf{0}$, finite branching giving a uniform horizon by K\"onig's lemma) directly yields \textsc{EXPTIME}-hardness of $\mathrm{Rec}_\infty$. For $\mathrm{RecEx1}_\infty$ (under Assumption~\ref{assump:progress}) and $\mathrm{RecUniq}_\infty$, set $K_1 = 1$ (padding any extra coordinates with $0$), start from $B_0 = \{(s_0, e_1)\}$, and keep zero costs everywhere: every reachable pair retains spent vector $e_1$, so $E_{\{1\}}(B)$ and $\Uniq_1(B)$ hold at every nonempty belief in $G$.

\medskip
\noindent\textbf{Lower bounds for Case (3) ($m = 2$, binary-encoded $K$ and binary-encoded integer costs, \textsc{2EXPTIME}-hardness).}
Fix any language $L \in \textsc{2EXPTIME} = \textsc{AEXPSPACE}$~\cite{chandra1981alternation}, decided by a halting alternating Turing machine $M = (Q, Q_\exists, Q_\forall, \Sigma, \Gamma, \delta, q_0, q_{\mathrm{acc}}, q_{\mathrm{rej}})$ using tape of length $2^n$ on nonempty inputs $w = w_0 \cdots w_{|w|-1}$, where $n = p(|w|) \ge |w|$ is a polynomial (so $2^n \ge |w|$ and $n \ge 1$). Without loss of generality, $M$ has binary branching $d \in \{0,1\}$ at every $q \in Q_\exists \cup Q_\forall$, one tape head, and explicit boundary clamping. Represent each configuration $C_t$ as $(\gamma_0, \dots, \gamma_{2^n-1})$ over $\widehat{\Gamma} = \Gamma \cup (Q \times \Gamma)$ with a unique head symbol $(q, \sigma)$. For each cell $x \in \{0,\dots,2^n-1\}$ and branch $d \in \{0,1\}$, the next symbol $\gamma'_x$ in $C_{t+1}$ is a deterministic function $f_d(\gamma_{x-1}, \gamma_x, \gamma_{x+1})$ using boundary sentinel $\bot$ at $x-1 = -1$ and $x+1 = 2^n$ (extended arbitrarily to malformed 3-symbol windows).

Set $B_{\max} = 2^n - 1$ (binary length $n$). Let $G = \{g\}$, $F = \{f\}$, $A = \{\mathrm{bit}_0, \mathrm{bit}_1\} \cup \{\mathrm{sym}_\gamma : \gamma \in \widehat{\Gamma}\} \cup \{\mathrm{choose}_0, \mathrm{choose}_1, \mathrm{poll}_\forall, \mathrm{accept}\}$, and $O = \{o_{\mathrm{step}}, o_0, o_1, o_{\mathrm{done}}\}$ for $\mathrm{Rec}_\infty, \mathrm{RecEx1}_\infty$ (omitting $o_{\mathrm{done}}$ for $\mathrm{RecUniq}_\infty$). For $\mathrm{Rec}_\infty$, set $K = (B_{\max}, B_{\max})$, $u_0 = (0,0)$, $b_{\mathrm{off}} = (0,0)$; for $\mathrm{RecEx1}_\infty$, set $K = (B_{\max}+1, B_{\max})$, $u_0 = (1,0)$, $b_{\mathrm{off}} = (0,0)$; for $\mathrm{RecUniq}_\infty$, set $K = (B_{\max}+1, B_{\max}+1)$, $u_0 = (0,0)$, $b_{\mathrm{off}} = (1,1)$. Write $v = u_0 + b_{\mathrm{off}}$ for the initial audit offset, $c^{\mathrm{rec}}(k, b) = (2^k, 0)$ if $b=1$ else $(0, 2^k)$, and $c^{\mathrm{mat}}(k, b) = (2^k, 0)$ if $b=0$ else $(0, 2^k)$. For any action $a \in A$, let $\mathcal{O}_{\mathrm{sync}}(a) = \{o_0, o_1\}$ if $a = \mathrm{poll}_\forall$ and $\mathcal{O}_{\mathrm{sync}}(a) = \{o_{\mathrm{step}}\}$ otherwise. Define the \emph{retirement} macro $\mathrm{Retire}(s, a, \mathcal{O}_{\mathrm{sync}}(a))$ as adding $(g, o, \mathbf{0})$ for each $o \in \mathcal{O}_{\mathrm{sync}}(a)$ in $\mathrm{Rec}_\infty$ and $\mathrm{RecEx1}_\infty$, and adding $(g, o, (B_{\max}+1, 0))$ for each $o \in \mathcal{O}_{\mathrm{sync}}(a)$ in $\mathrm{RecUniq}_\infty$. Note that $\mathrm{Retire}$ is invoked \emph{only} on auxiliary (increment-check and audit) branches, never on the main branch; in $\mathrm{RecUniq}_\infty$, every auxiliary branch acquires $u_1 \ge 1$ upon forking (via $c_{\mathrm{inc}} = (1,0)$ in Rule~I1 and $b_{\mathrm{off}} = (1,1)$ in Rule~A1), so $u_1 + B_{\max} + 1 > B_{\max} + 1 = K_1$ and every retired auxiliary branch is pruned from the belief under aggregate enabling.

The coordinator broadcasts configurations $C_0, C_1, \dots, C_T$: each cell $y \in \{0,\dots,B_{\max}\}$ is announced by $n$ bit actions $\mathrm{bit}_{y_0}, \dots, \mathrm{bit}_{y_{n-1}}$ (LSB to MSB) followed by $\mathrm{sym}_{\gamma_y}$, and each configuration ends with a control action ($\mathrm{choose}_d$, $\mathrm{poll}_\forall$, or $\mathrm{accept}$). The explicit transition relation $J$ on $\mathrm{poly}(|M|, n)$ states is specified by the following rules:

\begin{enumerate}[label=\textbf{(\Alph*)},leftmargin=2.2em]
  \item \textbf{Terminals and progress baseline (Rules T1--T2).}
  \begin{itemize}[leftmargin=1.2em]
    \item \emph{T1 (Non-dummy terminal absorption):} For each $s \in \{g, f\}$ and every $a \in A$, add $(s, o, \mathbf{0}) \in J(s, a)$ for each $o \in \mathcal{O}_{\mathrm{sync}}(a)$. These are the \emph{only} non-dummy terminal transitions (in particular, $f$ has \emph{no} edge to $g$ on any observation, and $g$ never emits $o_{\mathrm{step}}$ on $\mathrm{poll}_\forall$).
    \item \emph{T2 (Progress $o_{\mathrm{done}}$ edge, $\mathrm{Rec}_\infty$ and $\mathrm{RecEx1}_\infty$ only):} For every $s \in S \setminus \{f\}$ and every $a \in A$, add $(g, o_{\mathrm{done}}, \mathbf{0}) \in J(s, a)$. At $g$, this is the sole additional terminal transition (a zero-cost self-loop on $o_{\mathrm{done}}$, preserving terminal freeze); $f$ has no $o_{\mathrm{done}}$ edge (any belief containing $f$ is already losing under $\mathrm{CPre}$ since $\pi_S(B) \cap F \neq \emptyset$). Together with T1 on $f$, every $(s,a) \in S \times A$ satisfies Assumption~\ref{assump:progress}.
  \end{itemize}

  \item \textbf{Main branch (Rules M1--M3; $O((n+1)(|w|+1)|Q||\widehat{\Gamma}|) = O(n^2 |Q| |\widehat{\Gamma}|)$ states).}
  Main states are $\mathrm{M}(\mathrm{init}, \mathrm{idx}, k, \mathrm{first}, z, o_{\mathrm{all}}, w_{\mathrm{prev}}, h)$ with $\mathrm{init}, \mathrm{first}, z, o_{\mathrm{all}} \in \{0,1\}$, $\mathrm{idx} \in \{0,\dots,|w|\}$ (saturating cell counter for $C_0$), $k \in \{0,\dots,n\}$, $w_{\mathrm{prev}} \in \widehat{\Gamma} \cup \{\bot\}$, $h \in \{\mathrm{none}\} \cup Q$, plus control states $\mathrm{C}(q)$ ($q \in Q \setminus \{q_{\mathrm{rej}}\}$). Initial state is $s_{\mathrm{init}} = \mathrm{M}(1, 0, 0, 1, 1, 1, \bot, \mathrm{none})$, with $B_0 = \{(s_{\mathrm{init}}, u_0)\}$.
  \begin{itemize}[leftmargin=1.2em]
    \item \emph{M1 (Reading bits $0 \le k < n$):} On $\mathrm{bit}_b$ ($b \in \{0,1\}$), update $z' = z \land (1-b)$ and $o'_{\mathrm{all}} = o_{\mathrm{all}} \land b$. If $k = n-1$, $\mathrm{first}=1$, and $z'=0$ (first cell is not $0^n$), go to $(f, o_{\mathrm{step}}, \mathbf{0})$. Otherwise advance to $\mathrm{M}(\mathrm{init}, \mathrm{idx}, k+1, \mathrm{first}, z', o'_{\mathrm{all}}, w_{\mathrm{prev}}, h)$ on $(o_{\mathrm{step}}, \mathbf{0})$. At $k=0$, also fork the increment-check and audit branches on $(\mathrm{bit}_b, o_{\mathrm{step}})$ (Rules~I1 and~A1 below).
    \item \emph{M2 (Reading symbol at $k = n$ and forced end at $1^n$):} On $\mathrm{sym}_\gamma$: if $\mathrm{init}=1$ and $\gamma$ disagrees with $C_0$'s expected symbol at $\mathrm{idx}$ ($(q_0, w_0)$ at $\mathrm{idx}=0$, $w_{\mathrm{idx}}$ for $1 \le \mathrm{idx} < |w|$, blank $\sqcup$ at $\mathrm{idx}=|w|$), go to $(f, o_{\mathrm{step}}, \mathbf{0})$. Update $h'$: if $\gamma = (q,\sigma) \in Q \times \Gamma$ and $h \neq \mathrm{none}$ (two heads), go to $(f, o_{\mathrm{step}}, \mathbf{0})$; else set $h' = q$ (or $h'=h$ if $\gamma \in \Gamma$). If $o_{\mathrm{all}} = 1$ (first all-ones address $1^n$), force row closure: if $h' \in \{\mathrm{none}, q_{\mathrm{rej}}\}$, go to $(f, o_{\mathrm{step}}, \mathbf{0})$, else go to $(\mathrm{C}(h'), o_{\mathrm{step}}, \mathbf{0})$. If $o_{\mathrm{all}} = 0$, advance to $\mathrm{M}(\mathrm{init}, \min(|w|,\mathrm{idx}+1), 0, 0, 1, 1, \gamma, h')$ on $(o_{\mathrm{step}}, \mathbf{0})$.
    \item \emph{M3 (Control phase $\mathrm{C}(q)$ and protocol violations):} From $\mathrm{C}(q_{\mathrm{acc}})$ on $\mathrm{accept}$, go to $(g, o_{\mathrm{step}}, c_{\mathrm{acc}})$ where $c_{\mathrm{acc}} = \mathbf{0}$ for $\mathrm{Rec}_\infty, \mathrm{RecEx1}_\infty$ and $c_{\mathrm{acc}} = (1,0)$ for $\mathrm{RecUniq}_\infty$. From $\mathrm{C}(q)$ with $q \in Q_\exists$ on $\mathrm{choose}_d$ ($d \in \{0,1\}$), go to $\mathrm{M}(0, |w|, 0, 1, 1, 1, \bot, \mathrm{none})$ on $(o_{\mathrm{step}}, \mathbf{0})$. From $\mathrm{C}(q)$ with $q \in Q_\forall$ on $\mathrm{poll}_\forall$, go to $\mathrm{M}(0, |w|, 0, 1, 1, 1, \bot, \mathrm{none})$ on $(o_0, \mathbf{0})$ and on $(o_1, \mathbf{0})$. Any other action $a$ from $\mathrm{M}$ or $\mathrm{C}$ goes to $(f, o, \mathbf{0})$ for each $o \in \mathcal{O}_{\mathrm{sync}}(a)$.
  \end{itemize}

  \item \textbf{Increment-check branches (Rules I1--I3; $O(n)$ states).}
  To enforce $y' = y + 1$ for every consecutive pair with $y < B_{\max}$, define states $\mathrm{IS}(c)$ ($c \in \{0,1\}$) and $\mathrm{IW}(\mathrm{rem}, p, c, \mathrm{ph})$ with $\mathrm{rem} \in \{0,\dots,n\}$, $p, c, \mathrm{ph} \in \{0,1\}$. Let $c_{\mathrm{inc}} = \mathbf{0}$ for $\mathrm{Rec}_\infty, \mathrm{RecEx1}_\infty$ and $c_{\mathrm{inc}} = (1,0)$ for $\mathrm{RecUniq}_\infty$.
  \begin{itemize}[leftmargin=1.2em]
    \item \emph{I1 (Fork at $k=0$ on $\mathrm{bit}_b$):} From $\mathrm{M}(\dots, k=0, \dots)$ on $\mathrm{bit}_b$ ($o_{\mathrm{step}}$, cost $c_{\mathrm{inc}}$), nondeterministically fork to $\mathrm{IW}(n, b \oplus 1, b, 0)$ (selecting $k^*=0$) and, if $n > 1$, to $\mathrm{IS}(b)$ (deferring selection).
    \item \emph{I2 (Scanning $y$):} From $\mathrm{IS}(c)$ on $\mathrm{bit}_b$ ($o_{\mathrm{step}}, \mathbf{0}$), transition to $\mathrm{IW}(n, b \oplus c, b \land c, 0)$ (selecting the current bit as $k^*$) and to $\mathrm{IS}(b \land c)$; on $\mathrm{sym}_\gamma$, call $\mathrm{Retire}(\mathrm{IS}(c), \mathrm{sym}_\gamma, \mathcal{O}_{\mathrm{sync}}(\mathrm{sym}_\gamma))$. From $\mathrm{IW}(\mathrm{rem}, p, c, 0)$ on $\mathrm{bit}_b$ ($\mathrm{rem} > 1$), go to $\mathrm{IW}(\mathrm{rem}-1, p, b \land c, 0)$ on $(o_{\mathrm{step}}, \mathbf{0})$. On $\mathrm{sym}_\gamma$: if $c=1$ (meaning $y = 1^n = B_{\max}$, no successor cell), call $\mathrm{Retire}(\mathrm{IW}(\mathrm{rem},p,1,0), \mathrm{sym}_\gamma, \mathcal{O}_{\mathrm{sync}}(\mathrm{sym}_\gamma))$; if $c=0$ and $\mathrm{rem} \ge 1$ (on legal prefixes $\mathrm{rem} = k^* + 1 \ge 1$), go to $\mathrm{IW}(\mathrm{rem}-1, p, 0, 1)$ on $(o_{\mathrm{step}}, \mathbf{0})$.
    \item \emph{I3 (Checking bit $k^*$ of $y'$):} From $\mathrm{IW}(\mathrm{rem}, p, 0, 1)$ on $\mathrm{bit}_b$: if $\mathrm{rem} > 0$, go to $\mathrm{IW}(\mathrm{rem}-1, p, 0, 1)$ on $(o_{\mathrm{step}}, \mathbf{0})$; if $\mathrm{rem} = 0$ (after $n$ intervening actions, hence at bit $k^*$ of $y'$, i.e.\ $n+1$ actions after bit $k^*$ of $y$), go to $(f, o_{\mathrm{step}}, \mathbf{0})$ if $b \neq p$, else call $\mathrm{Retire}(\mathrm{IW}(0,p,0,1), \mathrm{bit}_b, \mathcal{O}_{\mathrm{sync}}(\mathrm{bit}_b))$. On any unexpected action $a$ from any state $s$ in I1--I3, call $\mathrm{Retire}(s, a, \mathcal{O}_{\mathrm{sync}}(a))$.
  \end{itemize}

  \item \textbf{Transition-audit branches (Rules A1--A5; $O(n|\widehat{\Gamma}|^3)$ states).}
  \begin{itemize}[leftmargin=1.2em]
    \item \emph{A1 (Fork and record $y$):} From $\mathrm{M}(\dots, k=0, \dots, w_{\mathrm{prev}}, \dots)$ on $\mathrm{bit}_b$ ($o_{\mathrm{step}}$), fork to $\mathrm{AR}(1, w_{\mathrm{prev}}, b)$ at cost $b_{\mathrm{off}} + c^{\mathrm{rec}}(0, b)$. From $\mathrm{AR}(k, w_L, o_{\mathrm{all}})$ ($1 \le k < n$) on $\mathrm{bit}_b$, go to $\mathrm{AR}(k+1, w_L, o_{\mathrm{all}} \land b)$ on $(o_{\mathrm{step}}, c^{\mathrm{rec}}(k, b))$. After $k$ low bits $y_0, \dots, y_{k-1}$ with $a_k = \sum_{j=0}^{k-1} 2^j y_j$, the spent vector is $v + (a_k, 2^k - 1 - a_k)$; at $k = n$, this equals $v + (y, B_{\max} - y)$.
    \item \emph{A2 (Record 3-cell window with boundary sentinels):} From $\mathrm{AR}(n, w_L, o_{\mathrm{all}})$ on $\mathrm{sym}_\gamma$ ($o_{\mathrm{step}}, \mathbf{0}$): if $o_{\mathrm{all}}=1$ ($y=B_{\max}$, right boundary), go to $\mathrm{AWC}(w_L, \gamma, \bot)$; if $o_{\mathrm{all}}=0$, go to $\mathrm{ANN}(w_L, \gamma, 0)$, which reads $n$ bits of cell $y+1$ at zero cost (incrementing $k$) and on $\mathrm{sym}_{\gamma_{y+1}}$ enters $\mathrm{AWC}(w_L, \gamma, \gamma_{y+1})$.
    \item \emph{A3 (Wait for control action, learn $d$, or retire on $\mathrm{accept}$):} From $s = \mathrm{AWC}(w_L, w_C, w_R)$: self-loop on $\mathrm{bit}_b$ and $\mathrm{sym}_\gamma$ at $(o_{\mathrm{step}}, \mathbf{0})$; on $\mathrm{choose}_d$, go to $\mathrm{SI}(f_d(w_L, w_C, w_R), 0)$ on $(o_{\mathrm{step}}, \mathbf{0})$; on $\mathrm{poll}_\forall$, go to $\mathrm{SI}(f_0(w_L, w_C, w_R), 0)$ on $(o_0, \mathbf{0})$ and to $\mathrm{SI}(f_1(w_L, w_C, w_R), 0)$ on $(o_1, \mathbf{0})$; on $\mathrm{accept}$ (no successor row $C_{t+1}$), call $\mathrm{Retire}(s, \mathrm{accept}, \mathcal{O}_{\mathrm{sync}}(\mathrm{accept}))$.
    \item \emph{A4 (Scan $C_{t+1}$ and expire untriggered scans):} From $s = \mathrm{SI}(\gamma^*, 0)$ on $\mathrm{bit}_b$ ($o_{\mathrm{step}}$): either skip to $\mathrm{SI}(\gamma^*, 1)$ at cost $\mathbf{0}$, or trigger match to $\mathrm{AM}(\gamma^*, 1)$ at cost $c^{\mathrm{mat}}(0, b)$. From $\mathrm{SI}(\gamma^*, k)$ ($0<k<n$) advance $k \to k+1$ on $\mathrm{bit}_b$; from $\mathrm{SI}(\gamma^*, n)$ return to $\mathrm{SI}(\gamma^*, 0)$ on $\mathrm{sym}_\gamma$ (all at $(o_{\mathrm{step}}, \mathbf{0})$). From $s = \mathrm{SI}(\gamma^*, 0)$ on any control action $a \in \{\mathrm{choose}_d, \mathrm{poll}_\forall, \mathrm{accept}\}$, the scan never triggered during $C_{t+1}$: call $\mathrm{Retire}(s, a, \mathcal{O}_{\mathrm{sync}}(a))$.
    \item \emph{A5 (Address equality and symbol check):} From $\mathrm{AM}(\gamma^*, k)$ ($1 \le k < n$) on $\mathrm{bit}_b$, go to $\mathrm{AM}(\gamma^*, k+1)$ on $(o_{\mathrm{step}}, c^{\mathrm{mat}}(k, b))$. After $k$ low bits $y'_0, \dots, y'_{k-1}$ of cell $y'$ with $a'_k = \sum_{j=0}^{k-1} 2^j y'_j$, the accumulated spent vector is $v + (y, B_{\max} - y) + (2^k - 1 - a'_k, a'_k)$. When $y' = y$, writing $y = a'_k + 2^k h$ ($0 \le h < 2^{n-k}$), the two increments above $v$ are $2^k(h+1) - 1 \le B_{\max}$ and $B_{\max} - 2^k h \le B_{\max}$, so every prefix fits. At $k = n$, the total is $v + (B_{\max} + y - y', B_{\max} + y' - y)$, which is $\preceq K$ \emph{if and only if} $y = y'$. Thus every branch triggering at $y' \neq y$ is pruned by budget overflow during the $n$ bits, while $y' = y$ reaches $\mathrm{AM}(\gamma^*, n)$ with exact cost $K$. On $\mathrm{sym}_{\gamma'}$: if $\gamma' \neq \gamma^*$, go to $(f, o_{\mathrm{step}}, \mathbf{0})$; if $\gamma' = \gamma^*$, call $\mathrm{Retire}(\mathrm{AM}(\gamma^*, n), \mathrm{sym}_{\gamma'}, \mathcal{O}_{\mathrm{sync}}(\mathrm{sym}_{\gamma'}))$. On any unexpected action $a$ from any state $s$ in A1--A5, call $\mathrm{Retire}(s, a, \mathcal{O}_{\mathrm{sync}}(a))$.
  \end{itemize}
\end{enumerate}

\noindent\textbf{Prefix belief invariant and correctness (both directions).}
Say a public action--observation prefix $\sigma$ is \emph{legal non-dummy (pre-accept)} if it avoids $o_{\mathrm{done}}$, has not yet executed $\mathrm{accept}$, obeys the cell/control phase structure, emits $o_0$ or $o_1$ on $\mathrm{poll}_\forall$ and $o_{\mathrm{step}}$ on all other actions, and respects the initial-configuration, head, increment, and transition rules up to the current step. By induction on $|\sigma|$ from Rules T1--T2, M1--M3, I1--I3, A1--A5, the belief $B_\sigma = \Post_\sigma(B_0)$ satisfies:
\begin{enumerate}[label=(Inv\arabic*),leftmargin=2.8em]
  \item $(s_{\mathrm{main}}(\sigma), u_0) \in B_\sigma$, where $s_{\mathrm{main}}(\sigma)$ is the unique main-branch state tracking $\sigma$ (before $\mathrm{accept}$; executing $\mathrm{accept}$ from $\mathrm{C}(q_{\mathrm{acc}})$ moves this pair to $(g, u_0 + c_{\mathrm{acc}})$);
  \item for every unfinished increment check forked at a cell $y$ in the current configuration, each selected bit position $k^*$ whose comparison remains pending has its $\mathrm{IW}$ state in $B_\sigma$ with spent vector $u_0 + c_{\mathrm{inc}}$ and exact countdown to bit $k^*$ of $y'$, while unread positions of $y$ are represented by $\mathrm{IS}(\bigwedge_{j < k_{\mathrm{cur}}} y_j)$ with spent vector $u_0 + c_{\mathrm{inc}}$;
  \item \emph{current-row audits:} no audit exists for any unstarted cell of $C_t$; if cell $y$ of $C_t$ is currently in bit phase $1 \le k \le n$ with partial value $a_k = \sum_{j=0}^{k-1} 2^j y_j$, then $\mathrm{AR}(k, w_L, \bigwedge_{j<k} y_j)$ is in $B_\sigma$ with spent vector $v + (a_k, 2^k - 1 - a_k)$ (which equals $v + (y, B_{\max} - y)$ at $k = n$); every already-completed cell $y$ of $C_t$ has its $\mathrm{ANN}$ (if immediately preceding the current cell) or $\mathrm{AWC}$ state in $B_\sigma$ with spent vector $v + (y, B_{\max} - y)$; \emph{previous-row scans and matches:} when $t \ge 1$ with branch choice $d \in \{0,1\}$ taken between $C_{t-1}$ and $C_t$ (specifically $o_d$ on $\mathrm{poll}_\forall$), every cell $y \in \{0,\dots,B_{\max}\}$ of $C_{t-1}$ retains its skipping scan $\mathrm{SI}(\gamma^*_y, k_{\mathrm{cur}})$ at spent vector $v + (y, B_{\max} - y)$ throughout $C_t$ until control, and during bit phase $1 \le k \le n$ of the current cell $y'$ of $C_t$ (partial value $a'_k$), writing $w_{y,k} = v + (y, B_{\max}-y) + (2^k - 1 - a'_k, a'_k)$ for the accumulated spent vector of the matching branch forked at cell $y$ of $C_{t-1}$, $(\mathrm{AM}(\gamma^*_y, k), w_{y,k}) \in B_\sigma$ iff $w_{y,k} \preceq K$ (in particular, the equal-address branch $y = y'$ survives every prefix $1 \le k \le n$);
  \item on $\mathrm{poll}_\forall$, the main branch supplies both $o_0$ and $o_1$, \emph{no} state in $B_\sigma$ emits $o_{\mathrm{step}}$ (Rules T1, M3, I3, A3--A5), and $B_\sigma \cap (F \times \mathcal{U}_K) = \emptyset$.
\end{enumerate}

\emph{($\Rightarrow$) If $M$ accepts $w$:} The coordinator plays $M$'s finite accepting strategy tree, broadcasting each configuration $C_t$ honestly in order $0, 1, \dots, B_{\max}$, ending immediately after $1^n$, playing $\mathrm{choose}_d$ at $Q_\exists$, $\mathrm{poll}_\forall$ at $Q_\forall$, and $\mathrm{accept}$ at $q_{\mathrm{acc}}$. By (Inv1)--(Inv4):
\begin{itemize}[leftmargin=1.5em]
  \item In $\mathrm{Rec}_\infty$ and $\mathrm{RecEx1}_\infty$: on every $o_{\mathrm{done}}$ branch, Rule T2 maps every state in $B_\sigma$ to $g$ at zero cost (and the main branch supplies $(g, u_0)$ with $u_0 = (1,0)$ in $\mathrm{RecEx1}_\infty$, satisfying $E_{\{1\}}$). Along every non-dummy branch, no monitor ever enters $f$: every increment check sees $y'_{k^*} = (y+1)_{k^*}$ (or calls $\mathrm{Retire}$ on $y = 1^n$ at $\mathrm{sym}_\gamma$), every audit triggering at $y' \neq y$ is pruned by budget overflow, every audit triggering at $y' = y$ sees $\gamma'_y = f_d(w_L,w_C,w_R)$ and calls $\mathrm{Retire}$ (entering $g$ at zero cost), untriggered scans call $\mathrm{Retire}$ at row closure, and upon $\mathrm{accept}$ all newly forked $\mathrm{AWC}$ states and the main branch enter $g$ (carrying $(g,(1,0))$ in $\mathrm{RecEx1}_\infty$). Since the accepting tree is finite, every branch reaches $\mathcal{T}_{\mathrm{Rec}}$ (resp.\ $\mathcal{T}_{\mathrm{Ex1}}$) within a uniform finite horizon $h$.
  \item In $\mathrm{RecUniq}_\infty$: there is no $o_{\mathrm{done}}$ observation, and every auxiliary (increment-check and audit) branch carries $u_1 \ge 1$, so $\mathrm{Retire}$'s cost $(B_{\max}+1, 0)$ raises the first coordinate to $u_1 + B_{\max} + 1 > K_1$ and prunes every passing or forfeiting auxiliary branch from the belief. Upon $\mathrm{accept}$, every $\mathrm{AWC}$ and $\mathrm{SI}$ branch is pruned and the main branch transitions from $(\mathrm{C}(q_{\mathrm{acc}}), (0,0))$ to $(g, (1,0))$, yielding the exact singleton belief $\{(g,(1,0))\} \in \mathcal{T}_{\mathrm{Uniq}}$.
\end{itemize}

\emph{($\Leftarrow$) If $B_0 \in \mathrm{Win}(\mathcal{T})$:} Fix a finite-horizon winning strategy. Consider any first deviation from a legal non-dummy pre-accept prefix $\sigma$ (without assuming the deviating suffix satisfies the invariant): because $\sigma$ itself is legal non-dummy, (Inv1)--(Inv4) hold right before the deviating action. By (Inv1), $s_{\mathrm{main}}(\sigma) \notin G$ before $\mathrm{accept}$, so the coordinator cannot reach $G$ prematurely; any illegal action, wrong $C_0$, wrong $0^n$ start, extra/missing head, rejection $q_{\mathrm{rej}}$, or premature/delayed row end drives the main branch to $f$ on an available observation ($o_{\mathrm{step}}$, or $o_0,o_1$ on $\mathrm{poll}_\forall$), losing immediately since $\pi_S(B) \cap F \neq \emptyset$. By (Inv2), any consecutive cells with $y < B_{\max}$ and $y' \neq y+1$ differ at some bit $k^*$, driving the corresponding $\mathrm{IW}$ branch to $f$ on $o_{\mathrm{step}}$; together with forced closure at the first $1^n$ (Rule M2), every configuration has the exact cell sequence $0, 1, \dots, 2^n - 1$. By (Inv3)--(Inv4), at every $q \in Q_\forall$ the coordinator must play $\mathrm{poll}_\forall$ and win both $o_0$ and $o_1$, and if any cell $x$ of $C_{t+1}$ has $\gamma'_x \neq f_d(\gamma_{x-1}, \gamma_x, \gamma_{x+1})$, the equal-address audit branch from cell $x$ of $C_t$ survives every bit prefix of cell $x$ of $C_{t+1}$ to reach $\mathrm{AM}(\gamma^*_x, n)$ with exact cost $K$, and enters $f$ on $o_{\mathrm{step}}$ at $\mathrm{sym}_{\gamma'_x}$. Since the strategy wins in finite horizon and every leaf reaching $G$ must execute $\mathrm{accept}$ from $\mathrm{C}(q_{\mathrm{acc}})$, the non-dummy plays trace a finite accepting computation tree of $M$ on $w$.

\medskip
\noindent\textbf{Lower bounds for Case (4) (variable $m$, unit caps $K = \mathbf{1}^m$, $\{0,1\}^m$-valued costs, \textsc{2EXPTIME}-hardness).}
Retain Rules T1--T2, M1--M3, I1--I3, and A1--A5 with the following coordinate encoding. For $\mathrm{Rec}_\infty$, set $m = 2n$ with $K = \mathbf{1}^{2n}$, assigning bit $k \in \{0,\dots,n-1\}$ the coordinate pair $(2k+1, 2k+2) \subseteq [2n]$ for values $(0,1)$, and set $u_0 = b_{\mathrm{off}} = c_{\mathrm{inc}} = c_{\mathrm{acc}} = \mathbf{0}$. For $\mathrm{RecEx1}_\infty$ and $\mathrm{RecUniq}_\infty$, set $m = 2n+1$ with $K = \mathbf{1}^{2n+1}$ and designated marker coordinate $\mu = 2n+1 \in [m]$: in $\mathrm{RecEx1}_\infty$, set $u_0 = e_\mu$ and $b_{\mathrm{off}} = c_{\mathrm{inc}} = c_{\mathrm{acc}} = \mathbf{0}$; in $\mathrm{RecUniq}_\infty$, set $u_0 = \mathbf{0}$ and $b_{\mathrm{off}} = c_{\mathrm{inc}} = c_{\mathrm{acc}} = e_\mu$. Replace $c^{\mathrm{rec}}(k, b)$ by $e_{2k+1+b}$ and $c^{\mathrm{mat}}(k, b)$ by $e_{2k+1+(1-b)}$. In Rule~A1 for $\mathrm{RecUniq}_\infty$, fork $\mathrm{AR}(1, w_{\mathrm{prev}}, b)$ at cost $e_\mu + e_{1+b} \in \{0,1\}^{2n+1}$ (distinct coordinates $\mu$ and $1+b$); in Rule~I1 for $\mathrm{RecUniq}_\infty$, fork at cost $e_\mu$ (note that for $n=1$, the $y=1$ increment discharge occurs at $\mathrm{sym}_\gamma$ in Rule~I2 rather than on $\mathrm{bit}_b$, so every single edge cost remains in $\{0,1\}^m$). Define $\mathrm{Retire}(s, a, \mathcal{O}_{\mathrm{sync}}(a))$ as adding $(g, o, \mathbf{0})$ for each $o \in \mathcal{O}_{\mathrm{sync}}(a)$ in $\mathrm{Rec}_\infty, \mathrm{RecEx1}_\infty$, and adding $(g, o, e_\mu)$ for each $o \in \mathcal{O}_{\mathrm{sync}}(a)$ in $\mathrm{RecUniq}_\infty$.

The partial-address invariant (Inv3) adapts directly: after $k$ low bits of cell $y$ of $C_t$, $\mathrm{AR}$ carries spent vector $v + \sum_{j=0}^{k-1} e_{2j+1+y_j}$ (so at $k=n$ it holds $v + \sum_{j=0}^{n-1} e_{2j+1+y_j}$, preserved through $\mathrm{ANN}, \mathrm{AWC}, \mathrm{SI}$); during matching of cell $y'$ of $C_{t+1}$, after $k$ low bits $\mathrm{AM}$ adds $\sum_{j=0}^{k-1} e_{2j+1+(1-y'_j)}$, which stays $\preceq \mathbf{1}^m$ \emph{if and only if} $y'_j = y_j$ for all $0 \le j < k$ (pruning any mismatch on its first disagreeing bit, while $y' = y$ survives every prefix to reach $\mathrm{AM}(\gamma^*_y, n)$ with all $2n$ bit coordinates equal to~$1$). Synchronization on $\mathrm{poll}_\forall$ is identical to Case~(3) via $\mathcal{O}_{\mathrm{sync}}(\mathrm{poll}_\forall) = \{o_0, o_1\}$ (no state emits $o_{\mathrm{step}}$ on $\mathrm{poll}_\forall$). In $\mathrm{RecUniq}_\infty$, every auxiliary branch carries $u_\mu = 1$ from forking, so $\mathrm{Retire}$'s cost $e_\mu$ raises the marker coordinate to $u_\mu + 1 > K_\mu$ and prunes every retired auxiliary branch on $\mathcal{O}_{\mathrm{sync}}(a)$, while $\mathrm{accept}$ moves the main branch to $\{(g, e_\mu)\} \in \mathcal{T}_{\mathrm{Uniq}}$. Both directions of the reduction then follow by the same first-deviation argument as in Case~(3).
\end{proof}

\begin{corollary}[Unit-Valued Transition Costs at $m = 2$]
\label{cor:unit-m2}
In Theorem~\ref{thm:complexity}(3) ($m = 2$, binary-encoded $K = (K_1, K_2)$), $\mathrm{Rec}_\infty$, $\mathrm{RecEx1}_\infty$ (over $\mathcal{K}_{\mathrm{prog}}$), and $\mathrm{RecUniq}_\infty$ (over general contracts) remain \textsc{2EXPTIME}-hard even when all transition costs are restricted to $\{0,1\}^2$.
\end{corollary}

\begin{proof}
Set $B_{\max} = 2^n - 1$ and retain Rules T1--T2, M1--M3, and I1--I3 from Theorem~\ref{thm:complexity}(3) with $K = (B_{\max}, B_{\max}), u_0 = (0,0)$ for $\mathrm{Rec}_\infty$ and $\mathrm{RecUniq}_\infty$, and $K = (B_{\max}+1, B_{\max}), u_0 = (1,0)$ for $\mathrm{RecEx1}_\infty$ (with $c_{\mathrm{inc}} = (0,0)$ in all three modes and $c_{\mathrm{acc}} = (1,0)$ in $\mathrm{RecUniq}_\infty$). In $\mathrm{RecUniq}_\infty$ (general contracts, aggregate enabling), implement $\mathrm{Retire}(s, a, \mathcal{O}_{\mathrm{sync}}(a))$ by omitting the outgoing edge from $s$ on $a$ rather than spending $(B_{\max}+1, 0)$: under aggregate enabling, omitting an auxiliary branch's outgoing edge on $(a, o)$ yields the \emph{exact same} posterior $\Post_{a,o}(B)$ as giving it an edge whose cost exceeds $K$ (the auxiliary pair contributes nothing to $\Post_{a,o}(B)$, while the main branch keeps $\bigcup_o \Post_{a,o}(B) \neq \emptyset$ on every legal action and emits $f$ on every illegal action). Every transition in T1--T2, M1--M3, and I1--I3 then has cost in $\{0,1\}^2$.

Replace the bit-weighted audit branches (A1--A5) with a $\{0,1\}^2$-valued unary-per-cell scan spawned from the main branch at the start of each configuration $C_t$ (at $k=0$ of cell~$0$, at zero cost). Finite control stores only the scan phase, bit position $k \in \{0,\dots,n\}$, 3-symbol window (or $\gamma^*$), and a pending mismatch bit $\mathrm{err} \in \{0,1\}$ ($O(n|\widehat{\Gamma}|^3)$ states, no exponential counter):
\begin{enumerate}[leftmargin=1.5em]
  \item \emph{First-row scan ($C_t$):} The scan tracks $w_{\mathrm{prev}}$ and nondeterministically selects one cell $y \in \{0,\dots,B_{\max}\}$: on $\mathrm{sym}_\gamma$ of each cell before $y$ it pays $e_1 = (1,0)$; at cell $y$ it pays $(0,0)$ and records $(w_L, w_C)$ (setting $w_R = \bot$ if $o_{\mathrm{all}}=1$, else recording $w_R = \gamma_{y+1}$ at cell $y+1$); on $\mathrm{sym}_\gamma$ of each cell after $y$ it pays $e_2 = (0,1)$. On any unexpected action $a$, call $\mathrm{Retire}(s, a, \mathcal{O}_{\mathrm{sync}}(a))$.
  \item \emph{Control action ending $C_t$:} On $\mathrm{choose}_d$ (or $\mathrm{poll}_\forall$ on $o_d$), the scan stores $\gamma^* = f_d(w_L,w_C,w_R)$ and enters the second-row scan; on $\mathrm{accept}$, it calls $\mathrm{Retire}(s, \mathrm{accept}, \mathcal{O}_{\mathrm{sync}}(\mathrm{accept}))$.
  \item \emph{Second-row scan ($C_{t+1}$) and deferred reporting:} The scan nondeterministically selects one cell $z \in \{0,\dots,B_{\max}\}$: on $\mathrm{sym}_\gamma$ of each cell before $z$ it pays $e_2 = (0,1)$; at cell $z$ it pays $(0,0)$ and sets $\mathrm{err} = \mathbf{1}[\gamma'_z \neq \gamma^*]$ without transitioning to $f$ yet; on $\mathrm{sym}_\gamma$ of each cell after $z$ it pays $e_1 = (1,0)$. At the control action $a$ ending $C_{t+1}$ (including $\mathrm{accept}$), a surviving scan transitions to $(f, o, \mathbf{0})$ for each $o \in \mathcal{O}_{\mathrm{sync}}(a)$ if $\mathrm{err}=1$, and otherwise calls $\mathrm{Retire}(s, a, \mathcal{O}_{\mathrm{sync}}(a))$.
\end{enumerate}

\noindent\textbf{Delayed-error prefix invariant and correctness.}
On any legal non-dummy pre-accept prefix $\sigma$, Rules M1--M3 and I1--I3 maintain (Inv1), (Inv2), and (Inv4) unchanged. For the unary scans, after $j \in \{0,\dots,B_{\max}+1\}$ symbols of $C_t$: an unselected scan has spent $u_0 + (j, 0)$ (so at $j = B_{\max}+1$ its first coordinate exceeds $K_1$: $B_{\max}+1 > B_{\max}$ in $\mathrm{Rec}_\infty, \mathrm{RecUniq}_\infty$ and $B_{\max}+2 > B_{\max}+1$ in $\mathrm{RecEx1}_\infty$, pruning it from $\Post_{a,o_{\mathrm{step}}}(B_\sigma)$); a scan that selected cell $y < j$ has spent $u_0 + (y, j - 1 - y)$, which reaches $u_0 + (y, B_{\max}-y) \preceq K$ at row closure ($j = B_{\max}+1$). Note that in $\mathrm{Rec}_\infty$ and $\mathrm{RecEx1}_\infty$, Rule~T2 still supplies $(g, o_{\mathrm{done}}, \mathbf{0})$ at every non-$f$ state, so Assumption~\ref{assump:progress} holds globally even when a scan's $o_{\mathrm{step}}$ edge exceeds $K$ and is pruned from $\Post_{a,o_{\mathrm{step}}}(B_\sigma)$ (meanwhile the main branch stays feasible on $o_{\mathrm{step}}$ and supplies $(g, (1,0))$ for $\mathcal{T}_{\mathrm{Ex1}}$ on $o_{\mathrm{done}}$ or $\mathrm{accept}$).

After $j \in \{0,\dots,B_{\max}+1\}$ symbols of the successor row $C_{t+1}$, a scan that selected $y$ in $C_t$ has spent beyond $u_0$ exactly
\[
  \begin{cases}
    (y,\; B_{\max} - y + j) & \text{if no second cell has been selected yet}, \\
    (y + j - 1 - z,\; B_{\max} - y + z) & \text{if the scan selected } z < j,
  \end{cases}
\]
surviving in $B_\sigma$ precisely while this vector (plus $u_0$) stays $\preceq K$. At row closure ($j = B_{\max}+1$), the unselected case has second coordinate $2B_{\max} - y + 1 > B_{\max} = K_2$ and is pruned, while the selected case equals $u_0 + (B_{\max} + y - z, B_{\max} + z - y)$, which is $\preceq K$ \emph{if and only if} $y = z$. Because all increments are nonnegative, the branch that selects $z = y$ spends $(y, B_{\max} - y + j)$ beyond $u_0$ for $0 \le j \le y$ (before cell $y$ of $C_{t+1}$ is reached) and $(y + j - 1 - y, B_{\max} - y + y) = (j-1, B_{\max})$ for $y+1 \le j \le B_{\max}+1$; both vectors are $\preceq (B_{\max}, B_{\max})$, so the equal-address scan survives every prefix up to row closure.

For soundness ($\Rightarrow$), an honest strategy never sets $\mathrm{err} = 1$ on $z = y$; any unequal-address scan ($z \neq y$) that happens to set $\mathrm{err} = 1$ is pruned by budget overflow before row closure, so no scan ever enters $f$. For completeness ($\Leftarrow$), suppose a dishonest coordinator broadcasts a wrong symbol $\gamma'_y \neq \gamma^*_y$ at cell $y$ of $C_{t+1}$, setting $\mathrm{err} = 1$ on the equal-address scan. The coordinator \emph{cannot} escape this pending error by avoiding row closure: by (Inv1), the main branch stays outside $G$ throughout $C_{t+1}$ (since $\mathrm{accept}$ is legal only from $\mathrm{C}(q_{\mathrm{acc}})$, reached only after cell $1^n$), and any syntax, address, increment, or early/late closure violation already drives the main or increment branch to $f$ immediately. Thus any surviving non-dummy continuation must complete all $B_{\max}+1$ cells of $C_{t+1}$ and play a control action (including $\mathrm{accept}$), at which point the surviving equal-address scan with $\mathrm{err}=1$ transitions to $f$ on $\mathcal{O}_{\mathrm{sync}}(a)$ and loses immediately.
\end{proof}

\begin{theorem}[Collapse of $\mathrm{RecUniq}_\infty$ under Progress]
\label{thm:recuniq-prog}
Under Assumption~\ref{assump:progress} ($\mathcal{K}_{\mathrm{prog}}$), $\mathrm{RecUniq}_\infty$ is \textsc{EXPTIME}-complete even when the number of agents $m$ is part of the input and the caps $K \in \Nz^m$ and transition costs are encoded in binary (with $B_0$ given explicitly).
\end{theorem}

\begin{proof}
\emph{Hardness:} \textsc{EXPTIME}-hardness already holds at $m = 1, K_1 = 1$ with zero costs and $B_0 = \{(s_0, e_1)\}$ by Theorem~\ref{thm:complexity}(1).

\emph{Membership in \textsc{EXPTIME}:} Call a belief $B \subseteq S \times \mathcal{U}_K$ \emph{obstructive} if it contains any pair $(s,u) \in B$ with $|\supp(u)| \neq 1$. By Lemma~\ref{lem:progress-obs}, under Assumption~\ref{assump:progress} no obstructive belief belongs to $\mathrm{Win}(\mathcal{T}_{\mathrm{Uniq}})$, and for every action $a$ an obstructive belief has a nonempty obstructive successor $\Post_{a,o}(B)$ (via the zero-cost baseline edge). Collapse all obstructive beliefs to a single losing sink $\bot_{\mathrm{lose}}$.

For any non-obstructive belief $B$, every pair $(s,u) \in B$ has $u = \ell e_i$ for a unique $i \in [m]$ and $1 \le \ell \le K_i$. Define the axis-minimum summary $\Quot^{\mathrm{axis}}(B) = (d_{s,i}(B))_{s \in S,\, i \in [m]}$ by
\[
  d_{s,i}(B) = \min\bigl(\{\ell \in \{1, \dots, K_i\} : \ell e_i \in B_s\}\bigr) \in \{1, \dots, K_i\} \cup \{\infty\}
\]
(where $\infty$ denotes absence; if $K_i = 0$, $d_{s,i}(B) = \infty$ identically). Let $\mathcal{Q}^{\mathrm{axis}} = \{\bot_{\mathrm{lose}}\} \cup \prod_{s \in S} \prod_{i=1}^m (\{1,\dots,K_i\} \cup \{\infty\})$.

We verify that $\Quot^{\mathrm{axis}}$ commutes exactly with $\Post_{a,o}$ on non-obstructive beliefs (mapping to $\bot_{\mathrm{lose}}$ iff $\Post_{a,o}(B)$ is obstructive). Fix a non-obstructive $B$, action $a \in A$, and observation $o \in O$. For each $(s, i)$ with $d_{s,i} = d_{s,i}(B) < \infty$ and each transition $(t, o, c) \in J(s, a)$:
\begin{itemize}[leftmargin=1.5em]
  \item \emph{Case 1 ($c$ introduces a second coordinate, i.e.\ $\exists j \neq i,\; c_j \ge 1$):} Since every $u = \ell e_i \in B_s$ satisfies $\ell \ge d_{s,i}$ and $u_r = 0$ ($r \neq i$), there exists $\ell e_i \in B_s$ with $\ell e_i + c \preceq K$ \emph{if and only if} $d_{s,i} e_i + c \preceq K$ (i.e.\ $d_{s,i} + c_i \le K_i$ and $\forall r \neq i,\; c_r \le K_r$). When feasible, $(t, d_{s,i} e_i + c) \in \Post_{a,o}(B)$ has $|\supp(d_{s,i} e_i + c)| \ge 2$, making $\Post_{a,o}(B)$ obstructive, so the direct operator outputs $\bot_{\mathrm{lose}}$.
  \item \emph{Case 2 ($\supp(c) \subseteq \{i\}$, i.e.\ $c = c_i e_i$ with $c_i \ge 0$):} Every feasible $\ell e_i + c = (\ell + c_i) e_i$ stays on axis $i$ with support $\{i\}$, and the minimum feasible value contributed to $(t,i)$ is $d_{s,i} + c_i$ if $d_{s,i} + c_i \le K_i$, and $\infty$ otherwise. In particular, for terminal states $s \in G \cup F$, frozen accounting gives $t = s$ and $c = \mathbf{0}$, preserving $d_{s,i}$ unchanged.
\end{itemize}
Taking the coordinatewise minimum over all incoming Case~2 transitions yields $\Quot^{\mathrm{axis}}(\Post_{a,o}(B))$ exactly whenever no Case~1 transition is feasible, and $\bot_{\mathrm{lose}}$ otherwise.

\emph{Empty post-images and $\mathrm{CPre}$ correspondence.} The empty belief $\emptyset$ is vacuously non-obstructive and maps to the unique all-$\infty$ summary $q_\emptyset = (\infty)_{s \in S, i \in [m]} \in \mathcal{Q}^{\mathrm{axis}} \setminus \{\bot_{\mathrm{lose}}\}$ (every nonempty non-obstructive belief has at least one finite entry $d_{s,i} < \infty$, and every obstructive belief is nonempty). On a non-obstructive belief $B$, if no Case~1 transition is feasible on $(a, o)$ and no Case~2 transition is feasible on $(a, o)$ either, then $\Post_{a,o}(B) = \emptyset$ and the direct operator outputs $q_\emptyset$ (not $\bot_{\mathrm{lose}}$); conversely, if any Case~1 transition is feasible, $\Post_{a,o}(B)$ is nonempty and obstructive and maps to $\bot_{\mathrm{lose}} \neq q_\emptyset$. Hence $\Quot^{\mathrm{axis}}$ determines emptiness ($B = \emptyset \iff q = q_\emptyset$), so $\Post_{a,o}(B) \neq \emptyset \iff \Post^{\mathrm{axis}}_{a,o}(\Quot^{\mathrm{axis}}(B)) \neq q_\emptyset$ and $\mathrm{CPre}$'s quantification over observations $o$ with $\Post_{a,o}(B) \neq \emptyset$ matches the abstract transition graph on $\mathcal{Q}^{\mathrm{axis}}$ (quantifying over $o$ with $\Post^{\mathrm{axis}}_{a,o}(q) \neq q_\emptyset$). Finally, for $q \neq \bot_{\mathrm{lose}}$, $\pi_S(B) = \{s : \exists i,\; d_{s,i} < \infty\}$, so avoidance of $F$, containment in $G$, and $\bigvee_{i=1}^m \Uniq_i(B)$ (equivalently, $q \neq q_\emptyset$ and all finite entries $d_{s,i} < \infty$ lie on a single axis $i^*$) are determined by $q$. The exact posterior correspondence above is asserted only for non-obstructive source beliefs (from an obstructive source, the observations emitted by $\bot_{\mathrm{lose}}$ need not match those of the original belief). We therefore argue in two steps. First, by Lemma~\ref{lem:progress-obs}, no obstructive belief belongs to $\mathrm{Win}(\mathcal{T}_{\mathrm{Uniq}})$, and under Assumption~\ref{assump:progress} every action from an obstructive belief has a nonempty obstructive successor; replacing the obstructive losing region by the absorbing non-target sink $\bot_{\mathrm{lose}}$ (which never equals $q_\emptyset$) therefore preserves $\mathrm{Win}(\mathcal{T}_{\mathrm{Uniq}})$ exactly. Second, on the resulting game, the only non-sink sources are non-obstructive, so the correspondence above, emptiness, target membership, and failure avoidance hold, and the quotient criterion of Theorem~\ref{thm:complexity} applies to the modified game. The abstract state space has size
\[
  |\mathcal{Q}^{\mathrm{axis}}| = 1 + \prod_{i=1}^m (K_i + 1)^{|S|} = 1 + 2^{|S|\sum_{i=1}^m \log_2(K_i + 1)} = 2^{\mathrm{poly}(N_{\mathrm{in}})},
\]
since $\sum_{i=1}^m \log_2(K_i + 1) \le N_{\mathrm{in}}$. Each direct update takes $\mathrm{poly}(N_{\mathrm{in}})$ time, so computing the attractor on $\mathcal{Q}^{\mathrm{axis}}$ runs in \textsc{EXPTIME}.
\end{proof}

Theorem~\ref{thm:recuniq-prog} reconciles cleanly with Theorems~\ref{thm:scalar}(3) and~\ref{thm:complexity}(3)--(4): the \textsc{2EXPTIME}-hardness of $\mathrm{RecUniq}_\infty$ in Theorem~\ref{thm:complexity} relies on general contracts (aggregate enabling without Assumption~\ref{assump:progress}), whereas Theorem~\ref{thm:scalar}(3) characterizes \emph{trace-level} evaluation of $\Uniq_i(\Post_\sigma(B))$ on individual realized words rather than universal forcing.
\section{Algorithm and Storage Complexity}
\label{sec:alg}

All four direct update operators ($\Post^{\famF_0}$, $\Post^{\mathrm{ex1}}$, $\Post^{\mathrm{uniq}}$, $\Post^{\famF_1}$) act directly on their respective quotients without expanding to the full belief~$B$. Naive pairwise Pareto pruning on $N$ candidates takes $O(m N^2)$ time per bucket; thus worst-case vector counts do not by themselves imply a constant-factor runtime speedup on small sparse beliefs.

\paragraph{Storage bounds and non-attainability of the sum-of-widths bound.}
For uniform cap $K_1 = \dots = K_m = \bar{K} \ge 1$, the maximum antichain size in $\{0,\dots,\bar{K}\}^d$ is the middle-layer width $L(d, \bar{K}) = [x^{\lfloor d\bar{K}/2 \rfloor}](1 + x + \dots + x^{\bar{K}})^d$ (De Bruijn--Tengbergen--Kruyswijk~\cite{debruijn1951symmetric}). Per state~$s$:
\begin{itemize}[leftmargin=1.5em]
  \item \textbf{Full belief:} at most $(\bar{K}+1)^m$ vectors.
  \item \textbf{Level~0 ($\Quot_{\famF_0}$):} exact maximum $L(m, \bar{K})$ vectors.
  \item \textbf{$\Quot^{\mathrm{ex1}}$ and $\Quot^{\mathrm{uniq}}$:} exact maximum $L(m, \bar{K})$ vectors plus only $m$ bits ($\Quot^{\mathrm{ex1}}$) or $m$ integers in $\{0,\dots,\bar{K}+1\}$ ($\Quot^{\mathrm{uniq}}$).
  \item \textbf{Level~1 ($\Quot_{\famF_1}$):} $L(m, \bar{K}) + m L(m-1, \bar{K})$ is a \emph{sum-of-widths upper bound} on stored projected vectors, not always simultaneously attainable. Specifically, at $(m, \bar{K}) = (3, 2)$, the upper bound is $7 + 3 \times 3 = 16$, whereas the \emph{exact maximum is $15$} (ratio $15/27 = 0.556$): if any $|M_{\{i\}}| \le 2$, the total is at most $7 + 2 + 3 + 3 = 15$; if all three $|M_{\{i\}}| = 3$, each must be the unique size-3 antichain $\{(0,2),(1,1),(2,0)\}$ of $\{0,1,2\}^2$, restricting every vector $u \in B_s$ to satisfy $\sum_{j \neq i} u_j \ge 2$ whenever $u_i \ge 1$. Only $12$ vectors in $\{0,1,2\}^3$ satisfy this, their maximum antichain has size~$6$ (attained by all $6$ vectors of sum~$4$), yielding $6 + 9 = 15$.
\end{itemize}
Moreover, Level~1 does not save entries at $\bar{K}=1$ (where the upper bound exceeds Full for $m \ge 3$) and can even exceed Full for fixed $\bar{K}=2$ at large~$m$: at $(m,\bar{K})=(32,2)$, the belief of all rank-$33$ vectors yields $1{,}879{,}563{,}345{,}058{,}304$ Level-1 entries, exceeding $3^{32} = 1{,}853{,}020{,}188{,}851{,}841$. In contrast, $\Quot^{\mathrm{ex1}}$ and $\Quot^{\mathrm{uniq}}$ stay strictly below Full for all $m \ge 2, \bar{K} \ge 1$, both in vector count ($L(m, \bar{K})$) and in total vector-equivalent entries ($L(m, \bar{K}) + 1$, counting the $m$ extra scalars as one $m$-component entry). \emph{Proof:} The product poset $\{0, \dots, \bar{K}\}^m$ contains a chain of length $m\bar{K} + 1$ (from $\mathbf{0}$ to $(\bar{K}, \dots, \bar{K})$ increasing one coordinate by~$1$ per step). Any antichain intersects a chain in at most one element, so it omits at least $m\bar{K}$ elements of the poset; hence $L(m, \bar{K}) \le (\bar{K} + 1)^m - m\bar{K}$. For all $m \ge 2$ and $\bar{K} \ge 1$, $m\bar{K} \ge 2$, which gives $L(m, \bar{K}) < L(m, \bar{K}) + 1 \le (\bar{K} + 1)^m - 1 < (\bar{K} + 1)^m$. Table~\ref{tab:sizes} summarizes the bounds.

\begin{table}[t]
\centering
\caption{Per-state worst-case vector counts: Full $(\bar{K}+1)^m$, exact Level~0 $L(m,\bar{K})$ (which is also the exact vector count of $\Quot^{\mathrm{ex1}}$ plus $m$ bits and $\Quot^{\mathrm{uniq}}$ plus $m$ scalars), and the Level-1 sum-of-widths upper bound $L(m,\bar{K}) + m L(m-1,\bar{K})$. $^\dagger$At $(3,2)$, the exact Level-1 maximum is $15$ ($0.556$ of Full), strictly below the upper bound $16$.}
\label{tab:sizes}
\small
\begin{tabular}{@{}ccrrrrr@{}}
\toprule
$m$ & $\bar{K}$ & Full & L0 / Ex1 / Uniq vecs & L0 / Full & L1 UB & L1 UB / Full \\
\midrule
2 & 1 & 4    & 2   & 0.500 & 4   & 1.000 \\
2 & 2 & 9    & 3   & 0.333 & 5   & 0.556 \\
2 & 4 & 25   & 5   & 0.200 & 7   & 0.280 \\
\midrule
3 & 1 & 8    & 3   & 0.375 & 9   & 1.125 \\
3 & 2 & 27   & 7   & 0.259 & 16$^\dagger$ & 0.593 \\
3 & 4 & 125  & 19  & 0.152 & 34  & 0.272 \\
\midrule
4 & 1 & 16   & 6   & 0.375 & 18  & 1.125 \\
4 & 2 & 81   & 19  & 0.235 & 47  & 0.580 \\
4 & 4 & 625  & 85  & 0.136 & 161 & 0.258 \\
\midrule
5 & 1 & 32   & 10  & 0.312 & 40  & 1.250 \\
5 & 2 & 243  & 51  & 0.210 & 146 & 0.601 \\
5 & 4 & 3125 & 381 & 0.122 & 806 & 0.258 \\
\bottomrule
\end{tabular}
\end{table}

\section{Synthetic Verification and Matched-Policy Experiments}
\label{sec:exp}

All experiments are synthetic Python~3 scripts (standard library only) with fixed random seeds and saved JSON/JSONL outputs; no real LLM agents or external APIs are used.

\subsection{Independent Exhaustive and Random Theorem Verification}
Using a standalone verifier (\texttt{code/verify\_new\_theory.py}, seed \texttt{2026122299}) written directly from Definitions~\ref{def:quot} and~\ref{def:scalar}:
\begin{itemize}[leftmargin=1.5em]
  \item \textbf{Exhaustive small-grid commutation and query checks} on $K \in \{(0,0), (0,2), (1,1), (2,1), (1,1,1)\}$ across all nonempty single-state beliefs (all five caps have $|\mathcal{U}_K| \le 8$, so all nonempty single-state beliefs were enumerated exhaustively, including all $63$ for $K=(2,1)$) and $20$ random 2-state progress contracts ($13{,}640$ checks each for $\Quot^{\mathrm{ex1}}$ and $\Quot^{\mathrm{uniq}}$): \textbf{0} commutation or query errors.
  \item \textbf{Multi-step random rollouts} ($m \in \{2,3,4,5\}$, mixed $K_j \in \{0,1,2,3\}$, 4-step rollouts, $2{,}000$ checks): \textbf{0} errors for both $\Quot^{\mathrm{ex1}}$ and $\Quot^{\mathrm{uniq}}$.
  \item \textbf{One-step separation checks} when $M_\emptyset$ agrees: $422/422$ pairs separated for $\Quot^{\mathrm{ex1}}$ and $406/406$ pairs separated for $\Quot^{\mathrm{uniq}}$ (\textbf{0} failures).

  \item \textbf{Lattice check for Theorem~\ref{thm:scalar}(4)} (\texttt{code/verify\_lattice.py}, seed \texttt{2026122303}). For $240$ caps $K$ with $m \in \{1,2,3,4,5\}$ and $K_j \le 7$, including inactive coordinates, the script compares Level~0, $\Quot^{\mathrm{ex1}}$, $\Quot^{\mathrm{uniq}}$, and Level~1. For the $137$ caps with $\prod_j (K_j+1) \le 16$, all $899{,}127$ nonempty single-state beliefs are enumerated: the observed determination relations match the classification in Theorem~\ref{thm:scalar}(4) for every cap, with \textbf{0} mismatches (by $r$: $4$ caps with $r=0$, $33$ with $r=1$, $76$ with $r=2$, $23$ with $r=3$, $1$ with $r=4$). For the other $103$ caps, $1{,}500$ seeded random single-state beliefs and $1{,}000$ random beliefs on three states are drawn per cap. A sample can refute a predicted determination but cannot confirm one; \textbf{0} predicted determinations were refuted. On four sampled caps with $r=2$, namely $(0,4,4)$, $(4,0,4)$, $(4,4,0)$, and $(5,3)$, the sample did not produce a pair showing that $\Quot^{\mathrm{uniq}}$ fails to determine Level~1; this is inconclusive, and the pair $\{\mathbf{0}\}$ vs.\ $\{\mathbf{0}, K\}$ covers these caps analytically. The targeted witness pairs in the proof of part~(4) were evaluated on every cap where they apply, with \textbf{0} failures. The theorem rests on the proof for all $K$; the check only supports it.
  \item \textbf{End-to-end verification of Proposition~\ref{prop:fixed}, Theorem~\ref{thm:complexity}, Corollary~\ref{cor:unit-m2}, and Theorem~\ref{thm:recuniq-prog}} (\texttt{code/verify\_v5.py}, seed \texttt{20261223}). Implemented directly from the explicit transition rules in Section~\ref{sec:complexity}: (i)~$54/54$ end-to-end exact belief-game attractor checks across $6$ tiny alternating Turing machines ($0$-step accept/reject, existential, universal polling, and $2$-step alternation), all $3$ modes ($\mathrm{Rec}_\infty, \mathrm{RecEx1}_\infty, \mathrm{RecUniq}_\infty$), and all $3$ encodings (binary-encoded $m=2$, $\{0,1\}^2$-valued $m=2$, and variable-$m$ unit caps) passed with \textbf{0} mismatches and \textbf{0} syntactic violations (checking Assumption~\ref{assump:progress} on the progress modes $\mathrm{Rec}_\infty, \mathrm{RecEx1}_\infty$, and terminal freeze and cost domains on all three modes); (ii)~$5/5$ dishonest-coordinator trace checks at $n=2$ (wrapping after $1^2$, bad increment $0 \to 2$, cheated symbol on universal poll branch $o_1$, absence of any $o_{\mathrm{done}}$ edge from $f$ to $g$---so $\Post_{a,o_{\mathrm{done}}}(\{(f,u)\}) = \emptyset$---with $f$-persistence on $o_{\mathrm{step}}$, and $\{0,1\}^2$ row-closure error detection) behaved as proved; (iii)~repaired Proposition~\ref{prop:fixed} passed $16/16$ exhaustive Myhill--Nerode partition checks over $2{,}336$ nonterminal starting beliefs ($K \in \{(1,1),(2,0),(2,1),(1,1,1)\}$, \textbf{0} mismatches), plus confirmed the $W_1$ counterexample, the $W_0$ repair, and the terminal-state counterexample; and (iv)~Theorem~\ref{thm:recuniq-prog}'s $\Quot^{\mathrm{axis}}$ passed $392/392$ commutation checks and $120/120$ full-belief-game winning-set equivalence checks (\textbf{0} mismatches). These finite checks support the proofs and do not replace them.
\end{itemize}

\subsection{Experiment 1: Structured Contracts, Matched Timings, and Density Sweep}
We evaluate all four exact quotients (\texttt{L0}, \texttt{Ex1}, \texttt{Uniq}, \texttt{L1}) and five heuristics (\texttt{OneRep}: lexicographically smallest vector per state; \texttt{MinSum}: all minimum-$\ell_1$ vectors per state; \texttt{Pool}: scalar sum budget $\sum_i K_i$; \texttt{Env}: rectangular envelope $J^+$; \texttt{MaxHeur}: stores $(M_\emptyset, \max(B_s))$, propagating $\max(B_s)+c$ when $\preceq K$ and falling back to $M_\emptyset+c$ otherwise) on structured delegation contracts (\texttt{code/exp1\_contracts.py}, seeds \texttt{2026122251}--\texttt{2026122253}). Contract-level proportions use 95\% Wilson CIs; 3-step rollout proportions use contract-clustered bootstrap 95\% CIs ($1{,}000$ resamples). Table~\ref{tab:exp1} reports the results.

\begin{table}[t]
\centering
\caption{Experiment 1 on structured delegation contracts (95\% Wilson CIs for contract-level recovery; 95\% contract-clustered bootstrap CIs for 3-step rollout attribution). \texttt{L0} loss reports how often a recovery-only summary lacks information to answer $Q_{\{i\}}$, $E_{\{i\}}$, or $\Uniq_i$. \texttt{Ex1}, \texttt{Uniq}, and \texttt{L1} have \textbf{0} errors on their respective query languages. Mean vectors and matched Python wall-clock times (ms) are measured on the same rollout workload.}
\label{tab:exp1}
\scriptsize
\setlength{\tabcolsep}{2.0pt}
\resizebox{\linewidth}{!}{%
\begin{tabular}{@{}lcccccccc@{}}
\toprule
Setting & Full Win & L0 Rec & Pool / Env & L0 Info Loss & MaxHeur & Exact Err & Mean Vecs & Time (ms) \\
($N$ / steps) & & Err & Missed Win & (Marg / Ex1 / Uniq) & Marg Err & (Ex1/Uniq/L1) & (Full/L0/L1) & (Full/L0/Ex1/Uniq/L1) \\
\midrule
$m{=}2, n_S{=}6, h{=}3$ & 0.211 & \textbf{0} & 0.019 / 0.070 & 0.572 / 0.414 / 0.106 & 0.025 & \textbf{0 / 0 / 0} & 3.17 / \textbf{1.59} / 3.89 & 11.2 / 15.5 / 22.6 / 27.5 / 32.8 \\
($1000$ / $3000$) & {\tiny[0.187,0.237]} & & {\tiny[0.012,0.030]/[0.056,0.088]} & {\tiny[0.543,0.600]/[0.386,0.440]/[0.091,0.121]} & {\tiny[0.018,0.033]} & & & \\
\midrule
$m{=}3, n_S{=}8, h{=}3$ & 0.047 & \textbf{0} & 0.005 / 0.012 & 0.654 / 0.224 / 0.159 & 0.072 & \textbf{0 / 0 / 0} & 2.99 / \textbf{1.44} / 4.36 & 7.1 / 9.1 / 13.3 / 17.7 / 22.3 \\
($600$ / $1800$) & {\tiny[0.032,0.067]} & & {\tiny[0.002,0.015]/[0.006,0.024]} & {\tiny[0.624,0.684]/[0.197,0.251]/[0.137,0.184]} & {\tiny[0.056,0.089]} & & & \\
\midrule
$m{=}4, n_S{=}8, h{=}2$ & 0.007 & \textbf{0} & 0.000 / 0.000 & 0.708 / 0.130 / 0.199 & 0.104 & \textbf{0 / 0 / 0} & 2.99 / \textbf{1.39} / 5.01 & 3.6 / 4.4 / 6.6 / 9.4 / 12.2 \\
($300$ / $900$) & {\tiny[0.002,0.024]} & & {\tiny[0.000,0.013]/[0.000,0.013]} & {\tiny[0.668,0.747]/[0.101,0.162]/[0.164,0.233]} & {\tiny[0.077,0.136]} & & & \\
\bottomrule
\end{tabular}%
}
\end{table}

\paragraph{Key findings and density sweep.}
On these sparse small-$K$ beliefs (mean Full size $2.99$--$3.17$ vectors), \texttt{L0}, \texttt{Ex1}, and \texttt{Uniq} already cut vector storage in half ($1.39$--$1.59$ vectors, plus $m$ bits/scalars), whereas \texttt{L1} stores \emph{more} vectors than Full ($3.89$--$5.01$) and takes $\sim 3\times$ the Python wall-clock time of Full due to antichain-reduction overhead. Meanwhile, \texttt{L0} loses $57.2\%$--$70.8\%$ of marginal possible-blame queries, $13.0\%$--$41.4\%$ of singleton exact-support queries, and $10.6\%$--$19.9\%$ of unique-attribution queries, while \texttt{MaxHeur} errs on $2.5\%$--$10.4\%$ of marginal queries. In an independent density sweep (seed \texttt{2026122277}, $100$ random single-state beliefs per cell), \texttt{L1} achieves strong compression once beliefs become denser or $\bar{K}$ grows: at $(m,\bar{K})=(3,4)$ with density $0.6$, Full averages $75.0$ vectors vs.\ $1.8$ for \texttt{L0}/\texttt{Ex1}/\texttt{Uniq} ($2.4\%$) and $4.9$ for \texttt{L1} ($6.5\%$); at $(m,\bar{K})=(4,4)$ with density $0.6$, Full averages $375.0$ vectors vs.\ $2.6$ ($0.7\%$) for \texttt{L0}/\texttt{Ex1}/\texttt{Uniq} and $6.9$ ($1.8\%$) for \texttt{L1}.

\subsection{Experiment 2: Factorial Matched-Policy Simulation}
\label{sec:exp2}
This simulation compares record modes, rejection visibility, and scheduling under common random numbers (\texttt{code/exp2\_protocol\_sim.py}, $N=2{,}000$ paired episodes per setting, seeds \texttt{2026122261}--\texttt{2026122264}; raw paired records in \texttt{results/exp2\_paired\_s1..s4.jsonl}). Each episode draws a hidden regime once---single valid agent ($82\%$), principal double-delegation ($10\%$), or counterparty breach ($8\%$)---together with stale delays $d_\ell \sim \mathrm{Unif}\{0,\dots,K_\ell\}$ for revoked agents ($d_\ell = 0$ for valid agents), a random probe order, and observation noise replayed identically across five protocols: \texttt{Sep+Silent(Par)}, \texttt{Joint+Silent(Par)}, \texttt{Joint+VisRej(Par)} (parallel, $m$ messages per round), and \texttt{Joint+Silent(Ser)}, \texttt{Joint+VisRej(Ser)} (serialized, one message per round, round-robin over candidate agents).

Every protocol maintains exact \texttt{Full}, \texttt{L0}, \texttt{Ex1}, \texttt{Uniq}, and \texttt{L1} summaries of the same belief; decisions use only the surviving state set $\pi_S(B)$ and never the hidden regime. Probing lasts at most $h-1$ rounds. A protocol \emph{certifies} agent~$i$ when $\pi_S(B) = \{(\mathrm{single}, i)\}$, and safe-aborts when $\pi_S(B)$ contains only \texttt{double} or only \texttt{cp\_breach} states. Two timeout policies are scored:
\begin{itemize}[leftmargin=1.5em]
  \item \textbf{Policy A (certification only):} commit to $i$ when $i$ is certified; otherwise \texttt{safe\_abort} or \texttt{timeout}. A commit is \emph{clean} if the true state is $(\mathrm{single}, i)$ and a \emph{conflict} otherwise. Unused stale budget of other agents is ignored.
  \item \textbf{Policy B (forced commit at timeout):} as Policy~A, except that on timeout it commits at round $h$ to the first agent $i$ in the episode order with $(\mathrm{single}, i) \in \pi_S(B)$. Such a forced commit is clean only if the true state is $(\mathrm{single}, i)$ \emph{and} no other agent still holds unused stale budget.
\end{itemize}
The two policies therefore use different definitions of conflict for commits made without certification versus certified commits. We re-scored every certified commit under Policy~A with Policy~B's stricter rule (a clean commit with unused stale budget of another agent counts as a conflict). Of the $13{,}403$ certified protocol-episodes, none had unused stale budget held by another agent, so the re-scored outcomes are identical to Policy~A. This is an observation on these runs, not a proof that certified commits never leave stale budget.

Across all $40{,}000$ protocol-episodes, the true pair $(s_{\mathrm{true}}, u_{\mathrm{spent}})$ stayed in the belief at every step, and \texttt{Ex1}, \texttt{Uniq}, and \texttt{L1} had \textbf{0} query discrepancies against \texttt{Full}. Table~\ref{tab:exp2} reports the outcomes.

\begin{table}[t]
\centering
\caption{Experiment 2 factorial simulation ($N=2{,}000$ paired episodes/setting). The \texttt{Sep+Silent(Par)} row under Policy~A ($0.000$ clean, $1.000$ timeout) and the Policy~A conflict column (\textbf{0.000} for every protocol; 95\% Wilson upper bound $0.00192$ for $0/2000$) follow from the observation model and the scoring rules, as explained in the text. \texttt{UniqF} is strict $\exists i, \Uniq_i(B)$ on non-clean episodes (separate from regime identification \texttt{RegID}). \texttt{St/Msg}: mean rounds and physical messages under Policy~A.}
\label{tab:exp2}
\scriptsize
\setlength{\tabcolsep}{2.3pt}
\resizebox{\linewidth}{!}{%
\begin{tabular}{@{}llcccccccc@{}}
\toprule
Setting & Protocol & PolA Clean [95\% CI] & PolA Ab / TO & PolB Clean & PolB Conf & UniqF & RegID & L0mLoss & St / Msg \\
\midrule
$m{=}2$ & Sep+Silent(Par) & 0.000 {\tiny[0.000,0.002]} & 0.000 / 1.000 & 0.391 & 0.609 & 0.000 & 0.000 & 1.000 & 4.00 / 8.00 \\
$K{=}[1,2]$ & Joint+Silent(Par) & 0.700 {\tiny[0.679,0.719]} & 0.153 / 0.147 & 0.825 & 0.021 & 0.098 & 0.511 & 0.000 & 3.75 / 6.80 \\
$h{=}5$ & Joint+VisRej(Par) & \textbf{0.827} {\tiny[0.810,0.843]} & 0.172 / 0.001 & 0.828 & \textbf{0.000} & 0.217 & 0.994 & 0.000 & 2.71 / 4.60 \\
& Joint+Silent(Ser) & 0.234 {\tiny[0.216,0.253]} & 0.034 / 0.732 & 0.714 & 0.252 & 0.021 & 0.044 & 0.000 & 4.11 / 4.11 \\
& Joint+VisRej(Ser) & 0.675 {\tiny[0.655,0.696]} & 0.097 / 0.228 & 0.828 & 0.075 & 0.085 & 0.297 & 0.000 & 3.73 / 3.73 \\
\midrule
$m{=}3$ & Sep+Silent(Par) & 0.000 {\tiny[0.000,0.002]} & 0.000 / 1.000 & 0.276 & 0.725 & 0.000 & 0.000 & 1.000 & 5.00 / 15.00 \\
$K{=}[1,2,3]$ & Joint+Silent(Par) & 0.667 {\tiny[0.646,0.688]} & 0.144 / 0.189 & 0.829 & 0.028 & 0.286 & 0.433 & 0.000 & 4.71 / 12.78 \\
$h{=}6$ & Joint+VisRej(Par) & \textbf{0.834} {\tiny[0.817,0.850]} & 0.166 / 0.000 & 0.834 & \textbf{0.000} & 0.578 & 1.000 & 0.000 & 3.37 / 8.44 \\
& Joint+Silent(Ser) & 0.013 {\tiny[0.009,0.019]} & 0.008 / 0.979 & 0.339 & 0.653 & 0.013 & 0.008 & 0.000 & 5.00 / 5.00 \\
& Joint+VisRej(Ser) & 0.326 {\tiny[0.306,0.347]} & 0.094 / 0.580 & 0.545 & 0.360 & 0.059 & 0.139 & 0.000 & 4.81 / 4.81 \\
\midrule
$m{=}4$ & Sep+Silent(Par) & 0.000 {\tiny[0.000,0.002]} & 0.000 / 1.000 & 0.201 & 0.799 & 0.000 & 0.000 & 1.000 & 5.00 / 20.00 \\
$K{=}[1,1,2,3]$ & Joint+Silent(Par) & 0.622 {\tiny[0.601,0.643]} & 0.149 / 0.229 & 0.820 & 0.031 & 0.205 & 0.394 & 0.000 & 4.77 / 17.20 \\
$h{=}6$ & Joint+VisRej(Par) & \textbf{0.825} {\tiny[0.807,0.841]} & 0.175 / 0.000 & 0.825 & \textbf{0.000} & 0.393 & 1.000 & 0.000 & 3.40 / 11.11 \\
& Joint+Silent(Ser) & 0.002 {\tiny[0.001,0.005]} & 0.001 / 0.998 & 0.169 & 0.831 & 0.006 & 0.001 & 0.000 & 5.00 / 5.00 \\
& Joint+VisRej(Ser) & 0.124 {\tiny[0.111,0.140]} & 0.070 / 0.805 & 0.345 & 0.585 & 0.040 & 0.080 & 0.000 & 4.92 / 4.92 \\
\midrule
$m{=}3$ & Sep+Silent(Par) & 0.000 {\tiny[0.000,0.002]} & 0.000 / 1.000 & 0.214 & 0.785 & 0.000 & 0.000 & 1.000 & 3.00 / 9.00 \\
$K{=}[1,2,4]$ & Joint+Silent(Par) & 0.183 {\tiny[0.167,0.201]} & 0.053 / 0.764 & 0.608 & 0.340 & 0.055 & 0.065 & 0.000 & 3.13 / 9.02 \\
$h{=}4$ \emph{(tight)} & Joint+VisRej(Par) & \textbf{0.586} {\tiny[0.564,0.607]} & 0.151 / 0.264 & 0.703 & 0.146 & 0.199 & 0.364 & 0.000 & 2.97 / 7.75 \\
& Joint+Silent(Ser) & 0.000 {\tiny[0.000,0.002]} & 0.003 / 0.998 & 0.150 & 0.847 & 0.000 & 0.003 & 0.000 & 3.00 / 3.00 \\
& Joint+VisRej(Ser) & 0.083 {\tiny[0.072,0.096]} & 0.076 / 0.841 & 0.227 & 0.698 & 0.030 & 0.083 & 0.000 & 3.00 / 3.00 \\
\bottomrule
\end{tabular}%
}
\end{table}

\paragraph{Interpretation.}
\begin{enumerate}[leftmargin=1.5em]
  \item \textbf{Constructed outcomes.} Two entries of Table~\ref{tab:exp2} follow from the setup and are not empirical findings. (a)~In separated mode, the rectangular envelope maps the correlated and anti-correlated responses of a valid agent to one symbol \texttt{resp}. Hence $(\mathrm{single}, \ell)$ and $(\mathrm{cp\_breach}, \ell)$ produce the same observations and costs for every probe, and in every separated episode and every round the surviving set kept both, together with all \texttt{double} states. Certification $\pi_S(B) = \{(\mathrm{single}, i)\}$ is therefore impossible, which gives $0\%$ clean and $100\%$ timeout under Policy~A. (b)~Under Policy~A a conflict requires a certified agent $i$ while the true state is not $(\mathrm{single}, i)$. Since the true state stays in the belief, $\pi_S(B) = \{(\mathrm{single}, i)\}$ forces the true state to be $(\mathrm{single}, i)$. The zero conflict rate, and its Wilson bound, therefore checks the code and is not evidence about the protocols.
  \item \textbf{The new quotients are not exercised.} Decisions in this simulation depend only on $\pi_S(B)$, which Level~0 already determines. On \texttt{Joint} traces each observation induces a single cost vector per state in this probe model, so \texttt{L0} and \texttt{L1} coincide there; on \texttt{Sep} traces \texttt{L0} loses marginal possible-blame on every non-clean episode. Nothing in the protocol asks $E_{\{i\}}$ or $\Uniq_i$, so the simulation cannot separate $\Quot^{\mathrm{ex1}}$ or $\Quot^{\mathrm{uniq}}$ from Level~0 or Level~1 and gives no evidence about their value. Experiment~1 measures how often Level~0 cannot answer $E_{\{i\}}$ and $\Uniq_i$ on structured delegation rollouts, while $\Quot^{\mathrm{ex1}}$, $\Quot^{\mathrm{uniq}}$, and Level~1 answer them exactly; this is a query-level check, not a decision-level one. Experiment~3 below addresses this gap with a synthetic decision-level benchmark whose actions depend directly on $\Uniq_i$ and $E_{\{i\}}$.
  \item \textbf{Record correlation under Policy~B.} Under Policy~B, which guesses on timeout, \texttt{Sep+Silent(Par)} has $60.9\%$--$79.9\%$ conflicts, compared with $2.1\%$--$3.1\%$ for \texttt{Joint+Silent(Par)} on the three settings with slack deadlines. These rates depend on the forced-commit rule and its stale-budget clause.
  \item \textbf{Rejection visibility and scheduling.} Under Policy~A, visible rejection raises the clean rate of \texttt{Joint} protocols over silent rejection, for example from $0.700$ to $0.827$ at $m=2$ and from $0.183$ to $0.586$ in the tight $h=4$ setting. Parallel probing gives higher clean rates than serialized probing (for \texttt{Joint+VisRej}, $0.827$ vs.\ $0.675$ at $m=2$ and $0.825$ vs.\ $0.124$ at $m=4$), at more physical messages ($4.60$--$11.11$ vs.\ $3.73$--$4.92$ per episode).
  \item \textbf{Attribution on non-clean episodes.} On non-clean episodes with slack deadlines, \texttt{Joint+VisRej(Par)} identifies the regime (\texttt{double} or \texttt{cp\_breach}) in $99.4\%$--$100.0\%$ of cases, while strict single-agent attribution $\Uniq_i$ holds in $21.7\%$--$57.8\%$, because episodes in which every revoked agent drew $d_\ell = 0$ contain no stale fault to attribute.
\end{enumerate}

\subsection{Experiment 3: Decision-Level Evaluation of $\Quot^{\mathrm{ex1}}$ and $\Quot^{\mathrm{uniq}}$}
Because Experiment~2's decisions depend only on $\pi_S(B)$, it does not exercise $\Quot^{\mathrm{ex1}}$ or $\Quot^{\mathrm{uniq}}$. Using \texttt{code/exp3\_decision\_eval.py}, we evaluate all four quotients ($\Quot_{\famF_0}$, $\Quot^{\mathrm{ex1}}$, $\Quot^{\mathrm{uniq}}$, $\Quot_{\famF_1}$), Full belief, and non-exact heuristics under \emph{identical} action--observation traces on two synthetic $4$-state delegation contracts with $r \ge 3$: \textbf{S1} ($m=3, K=(2,2,2)$, horizon $T=6$, $N=1{,}000$, seed $2026122311$) and \textbf{S2} ($m=4, K=(2,2,2,2)$, $T=6$, $N=1{,}000$, seed $2026122312$). At the end of each episode, two synthetic decision tasks are scored:
\begin{itemize}[leftmargin=1.5em]
  \item \textbf{Task~A (Surgical single-agent revocation, driven by $\Uniq_i$):} Revoke agent~$i$ ($+10$ if true $\Uniq_i(B)$ holds; $-20$ if wrongful), or fall back to \texttt{FreezeAll} ($0$).
  \item \textbf{Task~B (Targeted single-agent audit dispatch, driven by $E_{\{i\}}$):} Dispatch a cheap single-agent audit on agent~$i$ ($+6$ if true $E_{\{i\}}(B)$ holds; $-12$ if invalid), or fall back to \texttt{AuditJoint} ($0$).
\end{itemize}
We compare exact controllers (\texttt{Full}, \texttt{L1}, $\Quot^{\mathrm{uniq}}$, $\Quot^{\mathrm{ex1}}$), sound conservative lower bounds (\texttt{L0-Sound} and $\Quot^{\mathrm{ex1}}$-Sound on Task~A; \texttt{L0-Sound} and $\Quot^{\mathrm{uniq}}$-Sound on Task~B, which dispatch \texttt{AuditSingle}$(i)$ iff $\exists w \in M_\emptyset(B_s)$ with $\supp(w)=\{i\}$), and non-exact heuristics (\texttt{Ex1-Heur}: $\Def_i \land e_i=1 \land \bigwedge_{j \neq i} e_j=0$; \texttt{L0-Heur}: unique $\Def_i$ on Task~A, $\exists w \in M_\emptyset$ with $w_i \ge 1$ on Task~B; \texttt{Uniq-Heur} on Task~B; and \texttt{Obs-Greedy}, which picks the unique most-frequent agent in fault-compatible observations without belief tracking).

\emph{By-construction versus measured outcomes.} By Theorems~\ref{thm:main}--\ref{thm:scalar}, \texttt{Full}, \texttt{L1}, and $\Quot^{\mathrm{uniq}}$ achieve identical exact decisions on Task~A (0\% wrongful revocations), and \texttt{Full}, \texttt{L1}, and $\Quot^{\mathrm{ex1}}$ achieve identical exact decisions on Task~B (0\% invalid audits); likewise, for $r \ge 2$, sound \texttt{L0} and sound $\Quot^{\mathrm{ex1}}$ have 0\% surgical revocations on Task~A by construction (any belief satisfying $\Uniq_i$ shares the same $M_\emptyset$ and $e$ with a co-fault belief). Those outcomes are code-verified (0 mismatches across $3{,}963$ and $3{,}967$ belief states) rather than empirical discoveries. The \emph{measured} quantities are: (i)~the rarity of true $\Uniq_i$ episodes, (ii)~wrongful-revocation and invalid-audit rates of heuristics, (iii)~the recall gap of sound \texttt{L0}/$\Quot^{\mathrm{uniq}}$ on Task~B (where singleton supports hidden behind $\mathbf{0} \in B_s$ are missed), and (iv)~empirical per-state storage.

\begin{table}[t]
\centering
\caption{Experiment~3 primary run (uniform transition sampling; $N=1{,}000$ synthetic episodes per setting, seeds $2026122311$ and $2026122312$). Exactness of \texttt{Full}/\texttt{L1}/$\Quot^{\mathrm{uniq}}$ on Task~A and \texttt{Full}/\texttt{L1}/$\Quot^{\mathrm{ex1}}$ on Task~B, and 0\% revocation of sound \texttt{L0}/$\Quot^{\mathrm{ex1}}$ on Task~A, hold by construction; heuristic error rates, Task~B sound recall gaps, and per-state storage (counting $m$ extra scalars as $+1$ vector-equivalent) are measured.}
\label{tab:exp3}
\scriptsize
\setlength{\tabcolsep}{3pt}
\begin{tabular}{@{}llrrrrrr@{}}
\toprule
Setting & Controller & A Util & A Wrong\% & B Util & B Rec\% & B Inv\% & Entries/State \\
\midrule
\multirow{7}{*}{\shortstack[l]{S1: $m{=}3$\\$K{=}(2,2,2)$\\True $\Uniq$: $1.3\%$\\True $E_{\{i\}}$: $33.0\%$}}
 & \texttt{Full} & $+0.130$ & $0.0$ & $+1.980$ & $100.0$ & $0.0$ & $4.92 / 20$ \\
 & \texttt{L1} & $+0.130$ & $0.0$ & $+1.980$ & $100.0$ & $0.0$ & $5.72 / 15$ \\
 & $\Quot^{\mathrm{uniq}}$ (B: sound) & $+0.130$ & $0.0$ & $+1.878$ & $94.8$ & $0.0$ & $\mathbf{3.15 / 8}$ \\
 & $\Quot^{\mathrm{ex1}}$ (A: sound) & $0.000$ & $0.0$ & $+1.980$ & $100.0$ & $0.0$ & $\mathbf{3.15 / 8}$ \\
 & \texttt{Ex1-Heur} / \texttt{Uniq-Heur} & $-3.090$ & $92.5$ & $-5.046$ & $94.8$ & $64.8$ & $3.15 / 8$ \\
 & \texttt{L0-Heur} & $-6.830$ & $96.4$ & $-7.236$ & $74.5$ & $74.7$ & $2.15 / 7$ \\
 & \texttt{Obs-Greedy} & $-14.090$ & $98.2$ & $-3.882$ & $80.9$ & $63.1$ & --- \\
\midrule
\multirow{7}{*}{\shortstack[l]{S2: $m{=}4$\\$K{=}(2,2,2,2)$\\True $\Uniq$: $1.7\%$\\True $E_{\{i\}}$: $27.7\%$}}
 & \texttt{Full} & $+0.170$ & $0.0$ & $+1.662$ & $100.0$ & $0.0$ & $6.57 / 48$ \\
 & \texttt{L1} & $+0.170$ & $0.0$ & $+1.662$ & $100.0$ & $0.0$ & $7.42 / 44$ \\
 & $\Quot^{\mathrm{uniq}}$ (B: sound) & $+0.170$ & $0.0$ & $+1.548$ & $93.1$ & $0.0$ & $\mathbf{3.46 / 17}$ \\
 & $\Quot^{\mathrm{ex1}}$ (A: sound) & $0.000$ & $0.0$ & $+1.662$ & $100.0$ & $0.0$ & $\mathbf{3.46 / 17}$ \\
 & \texttt{Ex1-Heur} / \texttt{Uniq-Heur} & $-2.430$ & $88.4$ & $-5.988$ & $93.1$ & $70.9$ & $3.46 / 17$ \\
 & \texttt{L0-Heur} & $-7.410$ & $95.7$ & $-7.896$ & $75.8$ & $78.4$ & $2.46 / 16$ \\
 & \texttt{Obs-Greedy} & $-13.790$ & $97.6$ & $-4.476$ & $82.3$ & $68.1$ & --- \\
\bottomrule
\end{tabular}
\end{table}

Table~\ref{tab:exp3} reports the primary uniform-sampling run against seven pre-registered checks. Six of seven checks pass in both settings: direct updates have 0 mismatches; $\Quot^{\mathrm{uniq}}$ and $\Quot^{\mathrm{ex1}}$ match \texttt{Full} on their respective tasks and outperform every non-exact controller; non-exact heuristics incur $88.4\%$--$98.2\%$ wrongful revocations on Task~A and $63.1\%$--$78.4\%$ invalid audits on Task~B; and both scalar quotients store strictly fewer entries per state than both \texttt{Full} and \texttt{L1} (mean $3.15$ vs.\ $4.92$ / $5.72$ in S1; $3.46$ vs.\ $6.57$ / $7.42$ in S2; notably, \texttt{L1}'s mean entries exceed \texttt{Full} in both settings). \emph{One pre-registered check fails in both settings:} we pre-set a $\ge 10\%$ recall gap between $\Quot^{\mathrm{ex1}}$ and sound \texttt{L0}/$\Quot^{\mathrm{uniq}}$ on Task~B, whereas the uniform run yields recall gaps of $5.15\%$ in S1 ($313/330$) and $6.86\%$ in S2 ($258/277$), because uniform transition sampling rapidly eliminates $\mathbf{0}$ from $B_s$. True unique-attribution episodes are also rare under uniform sampling ($1.3\%$ in S1, $1.7\%$ in S2).

\emph{Exploratory nominal-weighted variant (\texttt{code/exp3\_decision\_exploratory\_weighted.py}).} After inspecting the uniform run, we tested a frozen exploratory variant that weights feasible transitions ($4.0$ on nominal \texttt{ok}, $2.0$ on single-agent warnings/bursts, $1.0$ on multi-agent/ambiguous; no real-world data underlies these weights) on new, unseen seeds ($2026122321$ and $2026122322$, $N=1{,}000$ each). On these unseen seeds, true $\Uniq_i$ episodes remain rare ($4.3\%$ in S1, $3.4\%$ in S2), heuristic wrongful-revocation rates remain $85.7\%$--$95.0\%$, Task~B sound recall gaps rise to $10.81\%$ in S1 ($396/444$) and $12.94\%$ in S2 ($350/402$), and scalar quotient storage stays strictly below \texttt{Full} and \texttt{L1} (mean $2.60$ vs.\ $3.83$ / $4.37$ in S1; $2.89$ vs.\ $5.12$ / $5.61$ in S2).

\section{Limitations}
\label{sec:limits}

\begin{itemize}[leftmargin=1.5em]
  \item \textbf{Universal vs.\ fixed-contract minimality:} Our Myhill--Nerode lower bounds quantify over all progress-satisfying contracts $\mathcal{K}_{\mathrm{prog}}$ on $S$; for a specific fixed contract, bisimulation quotienting can be coarser, though Proposition~\ref{prop:fixed} shows that a single fixed contract with $|A| \le m+|S|$ actions, $|O|=2$, costs in $\{0,1\}^m \cap \mathcal{U}_K$, and $O(|S|(|S|+m))$ transitions (exact count $|S|(m+d)+d(r+1)$ for $d = |S \setminus (G \cup F)|$) already forces the exact universal quotients on nonterminal beliefs.
  \item \textbf{Centralized model and fault-support scope:} We model a single coordinator against a nondeterministic plant, and our attribution queries capture fault-count support compatibility rather than causal or normative responsibility.
  \item \textbf{Cumulative budgets only:} Sliding time windows or probabilistic decay violate spent-cost monotonicity; Theorem~\ref{thm:main} and Theorem~\ref{thm:scalar} do not directly apply there.
  \item \textbf{Synthetic evaluation only:} No real LLM agents, network partitions, or production revocation systems were tested. Level-1 projected antichains add memory and runtime overhead on small sparse beliefs (and at $\bar{K}=1$ or very large $m$ with $\bar{K}=2$), whereas $\Quot^{\mathrm{ex1}}$ and $\Quot^{\mathrm{uniq}}$ avoid that overhead when marginal possible-blame is not needed.
\end{itemize}

\section{Conclusion}
\label{sec:conc}

We characterized the exact minimal universal information states for finite-horizon worst-case recovery and post-hoc fault-support attribution under coordinatewise per-agent fault budgets $K \in \Nz^m$. For general downward-closed coalitional possible-blame $\{Q_I\}_{I \in \famF}$, the projected antichain quotient $\Quot_{\famF}(B)$ commutes exactly via the $I = I_0 \cup I_1$ partition, is one-step universally minimal on nonterminal starting beliefs over $\mathcal{K}_{\mathrm{prog}}$, and forms a strict $(r+1)$-level hierarchy ($r = |\{i : K_i \ge 1\}|$). For singleton exact support $\{E_{\{i\}}\}$ and unique single-agent attribution $\{\Uniq_i\}$ alongside recovery, the exact minimal quotients $\Quot^{\mathrm{ex1}}$ and $\Quot^{\mathrm{uniq}}$ add $m$ bits or $m$ capped integers per state to Level~0. Their lattice position depends on the number $r$ of active agents. For $r = 0$ all quotients coincide. For $r = 1$, $\Quot^{\mathrm{uniq}}$ equals Level~0, so Level~1 is strictly finer than necessary for $W_h + \{\Uniq_i\}$, while $\Quot^{\mathrm{ex1}}$ equals Level~1, so Level~1 is necessary on nonterminal starting beliefs for $W_h + \{E_{\{i\}}\}$. For $r = 2$, $\Quot^{\mathrm{uniq}}$ strictly refines $\Quot^{\mathrm{ex1}}$, and both lie strictly between Level~0 and Level~1. For $r \ge 3$ the two quotients are incomparable and both lie strictly between Level~0 and Level~1. Beyond universal minimality on nonterminal starting beliefs, a single fixed contract with $|A| \le m + |S|$ actions, $|O|=2$ observations, costs in $\{0,1\}^m \cap \mathcal{U}_K$, and $O(|S|(|S|+m))$ transitions (exact count $|S|(m+d)+d(r+1)$ for $d = |S \setminus (G \cup F)|$) already forces these exact quotients (Proposition~\ref{prop:fixed}). For unbounded-horizon strategy existence, $\mathrm{Rec}_\infty$ and $\mathrm{RecEx1}_\infty$ (under Assumption~\ref{assump:progress}) and $\mathrm{RecUniq}_\infty$ (under aggregate enabling) are \textsc{EXPTIME}-complete for $m=1$ (binary $K_1$) and fixed $m$ (unary $K$), and \textsc{2EXPTIME}-complete for $m=2$ (binary $K$, even with $\{0,1\}^2$-valued transition costs) and variable $m$ with unit caps $K = \mathbf{1}^m$ (Theorem~\ref{thm:complexity}, Corollary~\ref{cor:unit-m2}). Finally, imposing Assumption~\ref{assump:progress} on $\mathrm{RecUniq}_\infty$ collapses its complexity to \textsc{EXPTIME}-complete even with variable $m$ and binary-encoded caps (Lemma~\ref{lem:progress-obs}, Theorem~\ref{thm:recuniq-prog}).

\section*{Reproducibility Statement}
All scripts (\texttt{code/verify\_new\_theory.py}, \texttt{code/verify\_lattice.py}, \texttt{code/verify\_complexity\_and\_fixed.py}, \texttt{code/verify\_v5.py}, \texttt{verify\_v6\_repairs.py}, \texttt{code/exp1\_contracts.py}, \texttt{code/exp2\_protocol\_sim.py}, \texttt{code/exp3\_decision\_eval.py}, and the exploratory variant \texttt{code/exp3\_decision\_exploratory\_weighted.py}), fixed seeds, summary JSON files, and per-episode paired JSONL traces (\texttt{results/}) use Python~3 standard-library modules only and reproduce every reported table, count, and decision metric deterministically (wall-clock timings vary by hardware).

\section*{AI-Use Disclosure}
\noindent Generative AI was used extensively for the theorems, proofs, code, literature checking and English writing of this paper. The author has reviewed the entire manuscript and takes full responsibility for its content.

\bibliographystyle{plain}
\bibliography{refs}

\end{document}